\documentclass[11pt]{article}

\usepackage[preprint]{acl}

\usepackage{times}
\usepackage[T1]{fontenc}
\usepackage[utf8]{inputenc}
\usepackage{microtype}
\usepackage{inconsolata}
\usepackage{graphicx}
\usepackage{float}
\usepackage{capt-of}
\usepackage{booktabs}
\usepackage{algorithm}
\usepackage{algpseudocode}
\usepackage{tabularx}
\usepackage{textcomp}
\usepackage{xurl}
\usepackage{amsmath}

\usepackage{pgfplots}
\pgfplotsset{compat=1.18}
\usepgfplotslibrary{dateplot}
\usepackage{xcolor}
\usepackage{colortbl}

\definecolor{darkgreen}{RGB}{179,229,220}

\title{FIRMAS: An Evidence-Grounded Multi-Agent Review System \\for Quantamental Equity Allocation}

\author{
    \textbf{Loris Bergeron}\textsuperscript{1,2} \quad
    \textbf{Jérôme François}\textsuperscript{2} \quad
    \textbf{Radu State}\textsuperscript{2} \quad
    \textbf{Jean Hilger}\textsuperscript{3} \\
    \textsuperscript{1}Banque de Luxembourg \quad
    \textsuperscript{2}SnT, SEDAN, University of Luxembourg \\
    \textsuperscript{3}SnT, Finnovation Hub, University of Luxembourg \\
    \small{\textbf{Correspondence:} \texttt{loris.bergeron@blu.bank}}
}

\begin{document}

\maketitle

\begin{abstract}
Large Language Model (LLM) agents can write investment reviews at scale, but claims in their reports lack reliable links to evidence. We introduce FIRMAS, a \textbf{F}inancial \textbf{I}nvestment \textbf{R}eview \textbf{M}ulti-\textbf{A}gent \textbf{S}ystem. Its 14 LLM agents, from investment analysts to an investment committee, write quantamental stock reviews that combine quantitative models with fundamental analysis. Each claim is linked to retrieved evidence. Two evidence guardrails check analyst notes and the reports synthesized from them. They flag documents with unsupported or contradicted claims. The unsupported share rises from 2.1\% of notes to 10.6\% of reports, suggesting amplification during synthesis. A deterministic rule turns each committee brief into portfolio weights, so every weight remains traceable to claims and evidence. In a 52-week 2025 backtest of 15 European large-cap stocks, FIRMAS improves momentum selection, and the portfolio outperforms momentum (\texttt{MOM}) after transaction costs. Cumulative returns are 58.03\% net and 74.19\% gross, versus 34.18\% and 37.25\% for \texttt{MOM}. Risk-adjusted returns also exceed those of all other benchmarks. Estimated LLM inference costs total EUR 21.91 across all layers, about EUR 0.03 per brief. FIRMAS is publicly available.\footnote{\url{https://github.com/lrsbrgrn/firmas}}

\end{abstract}

\section{Introduction}
\label{s:introduction}

Active investment managers select stocks rather than track an index, and low-cost Exchange-Traded Funds (ETFs) put pressure on their fees. Ongoing costs fell 7\% for European Union (EU) active equity funds and 13\% for equity ETFs between 2020 and 2024~\cite{esma2026costs}. Their quantamental strategies combine quantitative models with fundamental analysis across heterogeneous data, macroeconomic conditions, and industry information~\cite{morganstanley_quantamental_investing}. Fixed costs are difficult to cut~\cite{mckinsey2025assetmanagement} and margins depend on better-informed investment decisions without proportional cost increases. Large Language Models (LLMs) can write investment reviews and synthesize data at scale~\cite{dong-etal-2025-large,chen-etal-2024-knowledge}. This eases the cost pressure. Auditing their outputs remains challenging~\cite{zhao2024explainability,iosco2025ai}, as inconsistencies between claims and evidence hinder manual verification.

\begin{figure}[!t]
\centering
\includegraphics[width=0.85\linewidth]{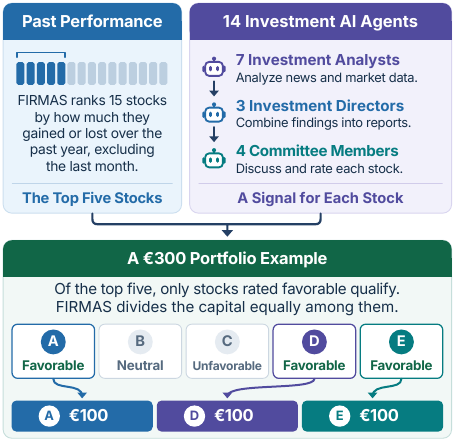}
\caption{\textbf{FIRMAS Concept.} News and market data feed a multi-agent review system that checks its outputs against retrieved evidence. The committee issues one evidence-grounded brief per stock-week. Within the 12--1 momentum top five, only stocks rated \texttt{FAVORABLE} qualify. The deterministic allocator weights them equally.}
\label{fig:firmas_concept}
\end{figure}

Thus, portfolio allocation must rely on claims grounded in evidence, as securities regulators emphasize for AI in investment services~\cite{esma2024ai}. Although LLMs can produce qualitative assessments~\cite{chen-etal-2024-knowledge,jin-etal-2026-finsight}, turning them into portfolio weights requires a deterministic allocation rule.

We introduce FIRMAS, a \textbf{F}inancial \textbf{I}nvestment \textbf{R}eview \textbf{M}ulti-\textbf{A}gent \textbf{S}ystem. Its 14 LLM agents conduct evidence-grounded stock reviews, while deterministic portfolio allocation stays separate, as Figure~\ref{fig:firmas_concept} shows. Evidence guardrails check every note from the investment analysts and every report from the investment directors against their sources. They flag unsupported or contradicted claims. Each stock-week receives a brief from the investment committee. It links claims to their sources and carries a directional signal (\texttt{FAVORABLE}, \texttt{NEUTRAL}, or \texttt{UNFAVORABLE}). The deterministic allocator selects the five stocks with the highest 12--1 momentum. This measure is the past-year return excluding the most recent month. Only selected stocks rated \texttt{FAVORABLE} by the committee receive equal weights. The agent roles mirror those in active investment teams, so FIRMAS fits incrementally into existing review processes.

We evaluate FIRMAS on 15 European large-cap stocks in a 52-week backtest (i.e., historical simulation) covering all of 2025. The backtest uses only data available at weekly cutoffs to prevent look-ahead bias.

Our contributions are threefold.

\begin{itemize}
    \item \textbf{Evidence-Grounded Claims.} Two evidence guardrails check every note and report against retrieved sources and flag unsupported or contradicted claims. Each evidence-grounded brief states what the evidence supports and includes all warnings for committee review.

    \item \textbf{Reproducible Allocations.} A deterministic rule maps committee signals and momentum rankings to portfolio weights without LLM inference. Every weight traces back to its brief, and allocation can be replayed on those same briefs each week under alternative rules.

    \item \textbf{Empirical Evaluation.} We measure claim flagging rates, blind inter-judge agreement on verdicts, signal reproducibility across seeds, and downstream portfolio performance in a 52-week backtest. Ablations isolate each component's contribution to the results.
\end{itemize}

\section{Related Work}
\label{sec:related_work}

Past returns determine momentum ranks, and higher-ranked stocks tend to outperform over the medium term~\cite{jegadeesh1993returns}. The 12--1 rule mitigates short-term reversals by skipping the latest month~\cite{jegadeesh1990evidence,asness2013value}. Stocks are often split into equally sized terciles~\cite{asness2013value}, but whether fundamental analysis improves top-tercile selection remains open. TradingAgents~\cite{xiao2025tradingagents} combines specialist analysis with debate, and FinCon~\cite{yu2024fincon} adds managerial feedback. QuantAgents~\cite{li-etal-2025-quantagents} simulates trading. Japanese equities have been studied with hierarchical teams~\cite{miyazaki2026toward}, while Chinese equities have been examined through simulations~\cite{guo2025mass}. AlphaAgents~\cite{zhao2025alphaagents} turns debate into equal-weight portfolios, whereas MarketSenseAI~\cite{fatouros2025marketsenseai,fatouros2026signal} evaluates retrieval-augmented analysis at the portfolio level. \citet{jia2026insidetradingloopmarkets} link LLM analysts to a momentum coordinator on a broker paper-trading account with deterministic fallback. It is unclear whether the recommendations outperform the momentum baseline after transaction costs.

Knowledge augmentation improves report consistency~\cite{chen-etal-2024-knowledge}. FinSight generates citation-aware multimodal reports~\cite{jin-etal-2026-finsight}, while HalluGuard checks claims against sources~\cite{bergeron2026halluguard}. Environmental, social, and governance (ESG) controversies have varying effects on firm value~\cite{FAURE2025107260}. This motivates separate monitoring of ESG issues~\cite{zhao2026advancing} and greenwashing~\cite{xu2026deepgreen}. Within one end-to-end multi-agent system, FIRMAS checks every note and report against retrieved evidence. Committee signals affect weights and exposure only indirectly through deterministic allocation.

\section{Problem Formulation}
\label{sec:problem}

At each weekly cutoff $t$, a policy $\pi$ uses only available information $\mathcal{D}_t$ to set nonnegative weights $\mathbf{w}_t=\pi(\mathcal{D}_t)$ summing to one, held for one week. The universe contains $N$ stocks, $\mathcal{U}=\{1,\ldots,N\}$, and $r_{i,t}$ denotes stock $i$'s price return over week $t$. We aim to maximize cumulative return,
\begin{equation}
\mathrm{CR}(\pi)=
\prod_{t=1}^{T}
\left(1+\sum_{i=1}^{N}w_{i,t}r_{i,t}\right)-1
\end{equation}
subject to annualized volatility below $25\%$, checked ex post. We separate LLM-based evidence-grounded review from deterministic allocation. This keeps every weight traceable through briefs and reports to evidence-grounded claims.

\section{Method}
\label{sec:method}

\subsection{FIRMAS Overview}
\label{subsub:firmas_overview}

\begin{figure*}[t]
\centering
\includegraphics[width=1\textwidth]{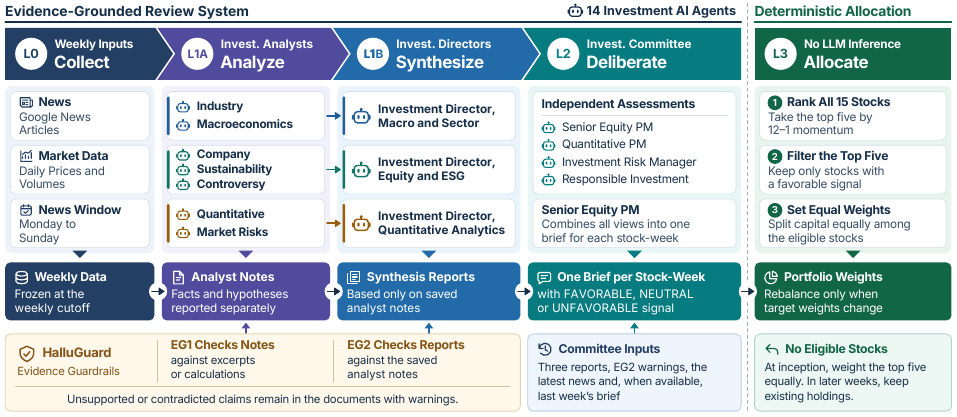}
\caption{\textbf{FIRMAS Workflow.} The system runs from weekly data (\texttt{L0}) to deterministic portfolio weights (\texttt{L3}).}
\label{fig:firmas_pipeline}
\end{figure*}

FIRMAS turns weekly data (\texttt{L0}) into portfolio weights using 14 LLM agents in three layers and then a deterministic allocator (\texttt{L3}), as Figure~\ref{fig:firmas_pipeline} shows. Seven investment analysts (\texttt{L1A}) write notes, three investment directors (\texttt{L1B}) synthesize reports, and a four-member investment committee (\texttt{L2}) issues briefs. Each artifact keeps its evidence links, so every portfolio weight traces through briefs, reports, and notes back to its sources.

Each week, \texttt{L0} freezes news and market data at a common cutoff. The analysts write notes with evidence-grounded claims, which \texttt{EG1} checks against retrieved evidence. The directors synthesize those notes into three reports, and \texttt{EG2} checks them against the underlying notes. The committee then issues one evidence-grounded brief per stock, labeled \texttt{FAVORABLE}, \texttt{NEUTRAL}, or \texttt{UNFAVORABLE}.

The deterministic allocator (\texttt{L3}) turns briefs into portfolio weights without LLM inference. It ranks stocks by 12--1 momentum, and only eligible \texttt{FAVORABLE} stocks receive equal weights. Notes, reports, and briefs remain available for audits.

\subsection{Data Collection}
\label{subsec:knowledge_layer}

\paragraph{News Retrieval.}
\texttt{L0} freezes Google News articles in 53 Monday--Sunday windows during 2025, each closing at the cutoff. Publication times come from each article's source page. We drop undated articles and those published over a day after the window closes. Date filters mitigate look-ahead bias by excluding information unavailable at decision time.

\paragraph{Query Construction.}
We organize weekly queries into five families covering companies, industries, macroeconomic conditions, sustainability, and controversies. Each family has facets for the aspects we monitor. The queries for week $t$ form the weekly query set $\mathcal{S}_t$.

Company facets use the SENTiVENT event taxonomy~\cite{jacobs2022sentivent} for events such as earnings and dividends. Industry facets track sub-industry developments, including export controls. Macroeconomic facets monitor market conditions such as the growth outlook. For these three families, Gemma~4~\cite{team2026gemma} generates reusable templates at temperature zero. Sustainability facets span the 17 Sustainable Development Goals (SDGs) with existing keyword lists~\cite{utoronto2022sdgkeywords}. Those lists are extended with the bibliometric LLM method ULA~\cite{bergeron2023ula}. Predefined queries for controversy facets address 25 ESG topics, including antitrust and litigation. Every query carries that week's date bounds and targets a stock, an entire sub-industry, or the market as a whole. Appendix~\ref{app:query_examples} gives example queries and query counts for each family.

In 2025, our queries returned 97,489 news results. For week $t$, we split the articles retrieved by $\mathcal{S}_t$ into 400-token chunks. We embed them with \texttt{mdbr-leaf-ir}~\cite{vujanic2026leaf} and store them in the frozen weekly corpus $\mathrm{C_{news}}$.

\paragraph{Market Data.}
At the same cutoff, \texttt{L0} freezes Yahoo Finance daily prices and volumes into the market data set $\mathrm{C_{market}}$. It converts non-EUR prices to EUR at closing exchange rates. Lookback windows cover 252 sessions for momentum and market risk, three years for drawdown and tail risk, and 20, 60, and 252 sessions for liquidity. Drawdown and tail risk measure declines from peaks and extreme losses. Liquidity reflects how easily shares trade.

\subsection{Analysis and Synthesis}
\label{subsub:analysis_reports}

\paragraph{Investment Analysts.} Seven investment analysts (\texttt{L1A}) turn frozen weekly inputs into notes. Each note separates documented facts and quantitative measurements from forward-looking hypotheses. Every claim links to its source excerpt. The note includes a factual summary and evidence gaps. The Industry, Macroeconomics, Company, Sustainability, and Controversy analysts search $\mathrm{C_{news}}$ within their family scopes using \texttt{news\_search}.

The Quantitative and Market Risk analysts instead use $\mathrm{C_{market}}$ data for their calculations. Industry writes one note per sub-industry-week and Macroeconomics one per week. The other five write one per stock-week. The Sustainability analyst classifies excerpts across the 17 SDGs with L\"etzSDG~\cite{bergeron2025leveraging} through \texttt{classify\_sdg}. No investment exclusions are applied (Appendix~\ref{app:agent_tools}).

\paragraph{Investment Directors.} Three investment directors (\texttt{L1B}) synthesize the \texttt{L1A} analysts' notes into reports. Using only those notes, each director produces one report with a factual overview, a separate analysis section, and evidence gaps. Evidence links from the underlying notes are preserved. Each week, the Investment Director for Macro and Sector combines Industry and Macroeconomics notes into one \texttt{context\_report} per sub-industry-week. From Company, Sustainability, and Controversy notes, the Investment Director for Equity and ESG produces one \texttt{corporate\_report} per stock-week. The Investment Director for Quantitative Analytics turns Quantitative and Market Risk notes into one \texttt{quant\_risk} report per stock-week.

\subsection{Evidence Guardrails}
\label{subsec:evidence_guardrails}

HalluGuard~\cite{bergeron2026halluguard} provides two evidence guardrails to keep unsupported claims from spreading downstream. \texttt{EG1} compares each analyst note with retrieved excerpts or calculations, while \texttt{EG2} compares each synthesis report with the notes used to build it. Every document receives a \texttt{grounded}, \texttt{unsupported}, or \texttt{contradicted} verdict, with a justification linking it to the evidence. The verdict and justification are passed downstream with the document. Flagged claims remain in the document rather than being removed.

\subsection{Investment Committee}
\label{subsec:stock_briefs}

The investment committee (\texttt{L2}) comprises four members: the Senior Equity Portfolio Manager, the Quantitative Portfolio Manager, the Investment Risk Manager, and the Responsible Investment Specialist. Each member assesses every stock independently using the three \texttt{L1B} reports, \texttt{EG2} warnings, and the previous brief. Members have no access to other members' contributions or current holdings. The previous brief provides committee memory. Members can compare current reports with it.

The Senior Equity Portfolio Manager then coordinates deliberation and synthesizes members' contributions into one evidence-grounded brief per stock-week. For each stock $i$ at week $t$, the brief assigns $s_{i,t}$, a directional signal labeled \texttt{FAVORABLE}, \texttt{NEUTRAL}, or \texttt{UNFAVORABLE}.

\subsection{Deterministic Allocation}
\label{subsec:portfolio_construction}

\paragraph{Momentum Ranking.}
Let $A_{i,t}(d)$ be stock $i$'s split- and dividend-adjusted close $d$ sessions before the weekly cutoff. These prices prevent artificial momentum drops from dividends. The deterministic allocator (\texttt{L3}) ranks stocks by 12--1 momentum over the past year, excluding the latest month.
\begin{equation}
m_{i,t}=A_{i,t}(21)/A_{i,t}(252)-1
\end{equation}
Following \citet{asness2013value}, the top-tercile filter gives $k=N/3=5$ for $N=15$. The candidate set collects the $k$ highest-momentum stocks.
\begin{equation}
B_t=\operatorname{TopK}_{i\in\mathcal{U}}(m_{i,t},k)
\end{equation}

\paragraph{Signal-Based Eligibility.}
The pre-specified long-only mandate prohibits short selling. The allocator restricts \(B_t\) to stocks with a \texttt{FAVORABLE} signal. The eligible set is \(Q_t = \{i \in B_t \mid s_{i,t} = \text{\texttt{FAVORABLE}}\}\).

\paragraph{Weights and Rebalancing.}
For nonempty $Q_t$, the allocator assigns equal target weights to eligible stocks and zero to all others.
\begin{equation}
w_{i,t}^{*}=
\begin{cases}
1/|Q_t| & \text{if } i\in Q_t\\
0 & \text{otherwise}
\end{cases}
\end{equation}
If $Q_t$ is empty at inception, $B_t$ is equally weighted and fully invested. Rebalancing to $\mathbf{w}_t^{*}$ occurs only when nonempty $Q_t$ differs from the held set. Otherwise, the hold rule keeps holdings fixed. Weights drift with prices between weekly rebalances.

\section{Experimental Setup}
\label{sec:experimental_setup}

\paragraph{Universe and Horizon.}
To reduce representation and weight biases, Algorithm~\ref{alg:universe} selects 15 stocks from the STOXX Europe 50 (SX5P)~\cite{stoxx2024factsheet} as of December 31, 2024. The sample covers nine countries, ten sectors, and 14 sub-industries (Appendix~\ref{app:universe}). Weekly news collection throughout 2025 yields 795 stock-week briefs across 53 collection windows. In 2025, the backtest makes portfolio decisions at 52 weekly cutoffs.

\paragraph{Benchmarks.}
We compare FIRMAS with four benchmarks, three of which are buy-and-hold portfolios. The momentum baseline (\texttt{MOM}) equally weights the 12--1 momentum top five and rebalances weekly without committee signals. Equal-Weight (\texttt{EW}) assigns equal initial weights to the 15 stocks. Index-Weight (\texttt{IW}) normalizes their SX5P weights to sum to one, while Full-Index (\texttt{FI}) holds all 50 index constituents. We exclude the systems reviewed in Section~\ref{sec:related_work}. They lack public code, are evaluated for under a year, are commercial, or report stock-level results without portfolio metrics.

\paragraph{Execution and Costs.}
Trades execute at the first open shared by all 15 stocks, and fractional shares are allowed. Holdings use daily closing prices excluding dividends. Every baseline thus shares the same price-return basis, with no dividend reinvestment or withholding taxes. Non-EUR prices, including opening prices, convert to EUR at same-day closing rates. Gross returns exclude transaction and inference costs. Net \texttt{CR} deducts 26.97 basis points (bps) per traded leg and excludes other commissions, foreign-exchange spreads, and hedging costs. The foreign-exchange spread is the buy-sell price gap, and hedging reduces currency risk.

\paragraph{Metrics.}
We report cumulative return (\texttt{CR}), annualized volatility (\texttt{VOL}), maximum drawdown (\texttt{MDD}), Sharpe (\texttt{SR}) and Sortino (\texttt{SOR}) ratios, and turnover (\texttt{TUR}, Appendix~\ref{app:metrics}). \texttt{CR} measures the total gain over 2025, \texttt{VOL} the fluctuations in returns, and \texttt{MDD} the largest drop from a previous peak. \texttt{SR} and \texttt{SOR} compare returns with the risk taken. \texttt{SOR} penalizes only downside fluctuations, and both ratios use the overnight euro reference rate (\texteuro{}STR) as their risk-free baseline. Turnover relates traded value to initial capital. Higher \texttt{CR}, \texttt{SR}, and \texttt{SOR} indicate better performance, while lower \texttt{VOL} and \texttt{MDD} indicate lower realized risk.

\paragraph{Volatility Ceiling.}
In the Synthetic Risk and Reward Indicator (SRRI), class~6 covers annualized volatility of at least 15\% but below 25\%~\cite{cesr2010srri}. The SX5P's annualized volatility of 17.1\% as of December 31, 2024 falls inside this band. We therefore use the class upper bound as the eligibility ceiling for our experiments.

\paragraph{Models.}
All agents use Gemma~4, and HalluGuard provides the evidence guardrails (Appendix~\ref{app:implementation}). We selected Gemma~4 because its January 2025 pre-training cutoff mitigates look-ahead bias over 2025. Main results use sampling seed~42.

\section{Results}
\label{sec:results}

\subsection{Guardrail Results}
\label{subsec:results_guardrails}

\paragraph{Verdict Analysis.}
HalluGuard flags 7.1\% of \texttt{EG1} notes and 13.3\% of \texttt{EG2} reports (Table~\ref{tab:guardrail_summary}). While the \texttt{unsupported} share climbs from 2.1\% of notes to 10.6\% of reports, the \texttt{contradicted} share falls from 5.0\% to 2.7\%. Corporate reports have the highest unsupported share at 19.4\% versus 2.3\% in the Company notes they synthesize (Appendix~\ref{app:guardrail_verdicts}). The rise is associated with \texttt{L1B} synthesis, which builds reports only from the notes. Without \texttt{EG2}, these claims would reach the committee unchanged. \texttt{EG2} flags them beforehand, so they remain available for human review. Evidence links allow each weight to trace back through briefs.

\begin{table}[htbp]
\centering
\footnotesize
\setlength{\tabcolsep}{3pt}
\begin{tabular}{@{}lrrrr@{}}
\toprule
\textbf{Stage} & \textbf{Grounded}
& \textbf{Contradicted} & \textbf{Unsupported} & \textbf{Flagged} \\
\midrule
\texttt{EG1} & 92.9\% & 5.0\% & 2.1\% & 7.1\% \\
\texttt{EG2} & 86.7\% & 2.7\% & 10.6\% & 13.3\% \\
\bottomrule
\end{tabular}
\caption{\textbf{Verdicts by Stage.} Shares among the checked documents at each stage. Flagged combines \texttt{Contradicted} and \texttt{Unsupported} shares.}
\label{tab:guardrail_summary}
\end{table}

\paragraph{Independent Evaluations.}
LLM judges, DeepSeek V4.1 Flash~\cite{xu2026deepseek} and GLM-5.3-Flash~\cite{zeng2026glm}, independently evaluate a class-stratified sample of 1,571 checked documents (25\%) without access to HalluGuard's verdicts. The judges agree with each other in 86.4\% of cases. Agreement with HalluGuard reaches 76.6\% for DeepSeek and 78.5\% for GLM (Appendix~\ref{app:blind_audit}). On \texttt{grounded} documents, agreement with HalluGuard exceeds 97\% (versus 91.4\% between the judges). Agreement drops to 53.9--57.4\% for \texttt{unsupported} and 18.9--27.8\% for \texttt{contradicted} verdicts (Appendix~\ref{app:guardrail_verdicts}). Flagged documents are those that need human review.

\subsection{Committee Briefs and Signals}
\label{subsec:results_signals}

\paragraph{Brief Quality.}
All briefs pass deterministic and attribution checks. Each names its sources, so every signal has an evidence-grounded brief. Each brief has one of three signal labels and a summary within 160 words. It includes two or three upside and downside drivers with source, evidence, and implication fields. Every brief cites \texttt{quant\_risk}, while 753 (94.7\%) cite \texttt{corporate\_report} and 575 (72.3\%) cite \texttt{context\_report}. DeepSeek scores each brief using G-Eval~\cite{liu2023g} (Appendix~\ref{app:brief_quality}). Relevance spans 3.94--4.00 across signals, and Fluency stays at 3.00. \texttt{FAVORABLE} briefs score highest on Coherence at 3.98, against 3.71 for \texttt{NEUTRAL} and 3.76 for \texttt{UNFAVORABLE}. \texttt{FAVORABLE} briefs score highest on Consistency, at 4.01 against 3.90 for \texttt{NEUTRAL} and 3.76 for \texttt{UNFAVORABLE}.

\paragraph{Signal Distribution.}
Across review windows, 11.1\% of the 795 briefs are \texttt{FAVORABLE}, while 58.5\% are \texttt{NEUTRAL} and 30.4\% are \texttt{UNFAVORABLE} (Appendix~\ref{app:signal_diagnostics}). Momentum candidates receive fewer \texttt{UNFAVORABLE} signals, 16.2\% versus 30.4\% universe-wide, but slightly more \texttt{FAVORABLE}, 12.8\% versus 11.1\%. At least one stock qualifies in 29 of 52 weeks (55.8\%). None does in the remaining 23 weeks, so the hold rule applies. Because \texttt{FAVORABLE} signals are rare, the hold rule keeps holdings fixed between rebalances. Prices then move the weights, and turnover falls.

\paragraph{Forward Returns by Signal.}
At common weekly cutoffs, \texttt{FAVORABLE} momentum candidates return 1.91\% over five sessions versus 0.16\% for \texttt{NEUTRAL} stocks (Welch's $p=0.001$, permutation $p=0.010$). Positive returns occur in 83.3\% of cases versus 50.9\%. Within the top five, \texttt{FAVORABLE} and \texttt{UNFAVORABLE} stocks show no significant mean difference ($p=0.82$), and their medians are similar at 1.71\% and 1.62\%. \texttt{FAVORABLE} returns are less volatile, with a standard deviation (SD) of 2.46\% versus 3.95\%. Positive weeks are more frequent at 83.3\% versus 71.8\% (Table~\ref{tab:signal_returns}). Against the non-\texttt{FAVORABLE} candidates, \texttt{FAVORABLE} stocks gain +0.96, +1.39, and +2.67 percentage points (pp) at 3, 5, and 21 sessions (Welch's $p=0.035$, $0.009$, $0.036$). The gap is associated with the lower returns of \texttt{NEUTRAL} stocks.

Universe-wide, \texttt{FAVORABLE} stocks are less volatile. SDs are 3.38\% versus 4.48\% for \texttt{UNFAVORABLE}. Stocks in $Q_t$ outperform other universe stocks by +1.20, +1.65, and +4.00~pp at 3, 5, and 21 sessions (Welch's $p=0.007$, $0.001$, $0.002$). The raw signal score shows no significant association with five-session returns (mean weekly cross-sectional ($\mathrm{IC}$) $=-0.04$, $p=0.40$, $n=48$).

For momentum candidates, the \texttt{FAVORABLE} signal has a defensive profile. Realized volatility is lower and positive weeks more frequent.

\begin{table}[htbp]
\centering
\footnotesize
\setlength{\tabcolsep}{3pt}
\begin{tabular}{@{}lrrrrr@{}}
\toprule
\textbf{Signal} & $\boldsymbol{N}$ & \textbf{Mean}
& \textbf{Median} & \textbf{SD} & \textbf{\% $>$ 0} \\
\midrule
\multicolumn{6}{@{}l}{\textit{Momentum Top Five}} \\
\texttt{FAVORABLE} & 30 & +1.91 & +1.71 & 2.46 & 83.3 \\
\texttt{NEUTRAL} & 171 & +0.16 & +0.19 & 3.32 & 50.9 \\
\texttt{UNFAVORABLE} & 39 & +2.08 & +1.62 & 3.95 & 71.8 \\
\midrule
\multicolumn{6}{@{}l}{\textit{Full Universe}} \\
\texttt{FAVORABLE} & 83 & +0.56 & +1.18 & 3.38 & 61.4 \\
\texttt{NEUTRAL} & 419 & -0.06 & +0.11 & 3.88 & 51.3 \\
\texttt{UNFAVORABLE} & 218 & +0.99 & +0.85 & 4.48 & 58.7 \\
\bottomrule
\end{tabular}
\caption{\textbf{Forward Returns.} Five-session returns (\%). N = stock-weeks. \% $>$ 0 = share of positive returns.}
\label{tab:signal_returns}
\end{table}

\subsection{Portfolio Performance}
\label{subsec:results_portfolio}

\paragraph{Full-Period Results.}
FIRMAS has the highest gross \texttt{CR} at 74.19\%, against 37.25\% for \texttt{MOM}, the strongest benchmark (Table~\ref{tab:overall_performance}). Its \texttt{SR} and \texttt{SOR} ratios exceed those of all four benchmarks, 2.65 and 3.88 versus 1.96 and 2.81 for \texttt{MOM}. FIRMAS nevertheless records the highest annualized volatility, at 20.82\%, but remains below the pre-specified 25\% ceiling. Its \texttt{MDD} is 11.04\%, lower than those of \texttt{EW}, \texttt{IW}, and \texttt{FI}, but higher than that of \texttt{MOM} (9.92\%).

FIRMAS holds one stock on 228 of 254 trading days (89.8\%) and averages 1.10 holdings. \texttt{FAVORABLE} signals narrow the candidate set, yielding a concentrated portfolio. Its Herfindahl--Hirschman Index (HHI) averages 0.949, against 0.200 for \texttt{MOM}. Importantly, three stocks generate 84.5\% of gross \texttt{CR} (Appendices~\ref{app:concentration} and~\ref{app:stock_attribution}).

\begin{table}[htbp]
\centering
\footnotesize
\setlength{\tabcolsep}{4pt}
\begin{tabular}{@{}lrrrrr@{}}
\toprule
\textbf{Benchmark} & \textbf{CR} & \textbf{VOL}
& \textbf{SR} & \textbf{SOR} & \textbf{MDD} \\
\midrule
FIRMAS
& \cellcolor{darkgreen}\textbf{74.19} & 20.82 & \cellcolor{darkgreen}\textbf{2.65}
& \cellcolor{darkgreen}\textbf{3.88} & 11.04 \\
\midrule
Momentum (\texttt{MOM}) & 37.25 & 15.54 & 1.96 & 2.81 & \cellcolor{darkgreen}\textbf{9.92} \\
Equal-Weight (\texttt{EW}) & 15.52 & \cellcolor{darkgreen}\textbf{13.30} & 0.98 & 1.30 & 14.16 \\
Full-Index (\texttt{FI}) & 13.62 & 13.83 & 0.83 & 1.10 & 17.41 \\
Index-Weight (\texttt{IW}) & 9.00 & 14.27 & 0.52 & 0.70 & 16.99 \\
\bottomrule
\end{tabular}
\caption{\textbf{Overall Performance.} Gross 2025 metrics for all benchmarks. Green cells mark the best values.}
\label{tab:overall_performance}
\end{table}

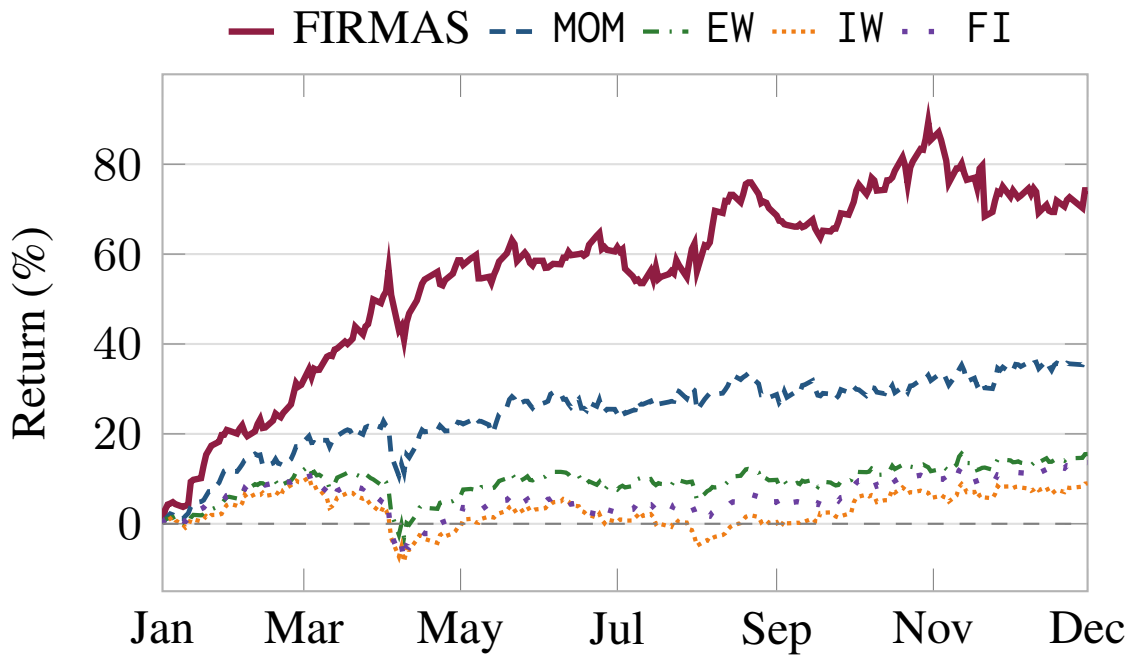
\begin{figure}[htbp]
\centering
\pgfplotstableread[col sep=comma]{
date,firmas_cr,mom_cr,ew_cr,iw_cr,fi_cr
2025-01-05,0.00,0.00,0.00,0.00,0.00
2025-01-06,3.09,0.93,0.99,1.11,0.97
2025-01-07,4.28,1.60,1.15,0.82,1.28
2025-01-08,4.50,2.23,1.38,1.11,1.48
2025-01-09,4.81,2.01,1.50,1.63,2.08
2025-01-10,4.37,1.14,0.34,0.76,1.21
2025-01-13,3.75,1.14,-0.21,-0.21,0.63
2025-01-14,4.01,1.77,-0.54,-0.89,0.53
2025-01-15,4.23,2.31,-0.10,-0.53,1.23
2025-01-16,9.35,3.77,1.33,1.05,2.92
2025-01-17,9.79,4.67,1.98,0.98,3.42
2025-01-20,10.14,4.93,1.88,0.52,3.30
2025-01-21,12.96,5.26,2.08,0.98,3.59
2025-01-22,15.39,6.22,2.69,1.70,4.28
2025-01-23,16.36,7.17,2.80,1.26,4.48
2025-01-24,17.37,7.19,3.18,1.95,4.73
2025-01-27,18.26,9.14,3.95,2.00,4.64
2025-01-28,19.76,10.50,4.47,2.21,4.76
2025-01-29,19.81,11.77,5.22,3.34,5.42
2025-01-30,20.87,12.02,5.91,4.18,6.28
2025-01-31,20.69,11.79,6.00,4.46,6.45
2025-02-03,20.07,11.64,5.63,4.01,5.66
2025-02-04,21.14,12.38,5.76,3.78,5.81
2025-02-05,21.89,13.20,6.32,4.57,6.48
2025-02-06,20.30,14.19,8.02,6.47,7.86
2025-02-07,19.50,14.52,7.65,5.71,7.32
2025-02-10,20.56,15.55,8.81,6.57,8.00
2025-02-11,22.19,15.21,8.64,6.35,8.31
2025-02-12,23.24,15.34,9.05,6.40,8.32
2025-02-13,21.32,13.00,9.01,6.90,9.08
2025-02-14,21.43,12.82,8.63,6.21,8.64
2025-02-17,22.95,13.48,8.85,6.49,9.02
2025-02-18,24.50,14.42,9.45,7.06,9.54
2025-02-19,24.03,13.45,8.59,6.71,8.80
2025-02-20,23.70,13.27,8.08,6.12,8.67
2025-02-21,24.68,12.97,8.84,7.54,9.35
2025-02-24,26.56,14.37,9.64,8.57,9.27
2025-02-25,28.90,15.64,10.35,9.29,9.53
2025-02-26,31.30,17.18,11.54,9.61,10.32
2025-02-27,30.55,17.20,11.32,9.27,9.94
2025-02-28,30.91,17.68,11.57,9.23,10.16
2025-03-03,34.36,19.51,12.95,10.29,11.22
2025-03-04,32.68,18.04,11.21,8.49,9.09
2025-03-05,34.50,18.10,11.56,8.82,9.92
2025-03-06,34.21,17.74,10.78,7.60,8.97
2025-03-07,34.26,18.61,10.91,7.69,8.68
2025-03-10,37.18,18.58,9.75,5.64,7.17
2025-03-11,37.48,17.12,7.85,3.54,5.23
2025-03-12,37.33,18.35,8.73,3.90,5.85
2025-03-13,38.77,18.69,8.95,4.57,6.00
2025-03-14,39.02,19.56,10.28,5.80,7.34
2025-03-17,40.52,20.67,11.06,6.58,8.22
2025-03-18,40.02,20.92,11.37,6.88,8.68
2025-03-19,40.57,20.72,11.42,6.88,8.95
2025-03-20,41.17,19.76,11.10,6.85,8.63
2025-03-21,43.86,20.76,11.05,6.30,8.25
2025-03-24,42.12,19.89,10.23,5.57,7.78
2025-03-25,43.91,21.45,11.05,5.80,8.53
2025-03-26,44.41,21.73,10.62,5.02,7.86
2025-03-27,46.91,21.55,10.17,4.21,7.22
2025-03-28,49.90,22.10,9.89,3.88,6.61
2025-03-31,49.10,21.43,8.67,2.54,5.11
2025-04-01,50.70,22.83,9.93,3.84,6.17
2025-04-02,51.65,21.82,9.28,3.03,5.69
2025-04-03,56.49,21.39,7.46,1.29,2.63
2025-04-04,50.90,15.22,2.48,-3.18,-2.34
2025-04-07,43.11,10.65,-2.47,-7.34,-6.70
2025-04-08,44.01,13.30,-0.02,-5.13,-4.74
2025-04-09,40.97,11.38,-3.05,-8.45,-8.15
2025-04-10,44.81,15.38,0.17,-5.75,-4.96
2025-04-11,46.81,14.73,-0.20,-5.79,-5.24
2025-04-14,49.70,17.69,2.21,-3.54,-3.04
2025-04-15,51.55,19.68,3.58,-2.57,-2.01
2025-04-16,53.39,20.90,4.15,-2.76,-1.77
2025-04-17,54.34,20.45,3.56,-3.37,-2.18
2025-04-22,56.04,20.84,3.33,-4.26,-2.13
2025-04-23,53.29,21.84,4.68,-2.52,0.04
2025-04-24,53.04,21.27,4.88,-2.13,0.36
2025-04-25,54.24,20.64,4.54,-2.79,0.56
2025-04-28,55.64,20.73,5.06,-2.15,1.12
2025-04-29,57.19,21.53,5.42,-1.62,1.52
2025-04-30,58.63,22.60,6.27,-0.74,1.73
2025-05-01,58.63,22.49,6.25,-0.67,1.63
2025-05-02,57.59,22.20,7.62,0.94,3.61
2025-05-05,59.03,22.97,7.75,1.10,3.56
2025-05-06,59.38,23.82,7.63,0.69,3.31
2025-05-07,59.78,23.43,7.06,0.32,2.48
2025-05-08,54.59,22.81,7.36,0.23,2.63
2025-05-09,54.59,22.80,8.15,1.08,3.10
2025-05-12,54.94,22.03,8.31,1.60,4.37
2025-05-13,53.67,20.15,7.89,1.49,4.27
2025-05-14,55.42,20.94,8.02,1.38,4.01
2025-05-15,56.74,22.75,8.72,1.97,4.38
2025-05-16,58.36,24.44,9.52,2.32,5.10
2025-05-19,60.16,25.93,10.12,2.89,5.27
2025-05-20,61.60,27.65,10.90,3.70,5.90
2025-05-21,63.08,28.31,11.04,4.02,5.94
2025-05-22,62.22,27.78,10.21,3.06,5.09
2025-05-23,58.45,26.50,9.15,2.20,3.97
2025-05-26,60.31,27.29,10.12,3.30,5.02
2025-05-27,59.55,27.28,10.55,3.90,5.42
2025-05-28,58.02,26.47,9.76,2.85,4.50
2025-05-29,57.48,25.75,9.66,2.88,4.39
2025-05-30,58.52,26.48,10.11,3.18,4.56
2025-06-02,58.52,26.79,10.28,3.36,4.63
2025-06-03,56.94,26.99,10.52,3.47,4.87
2025-06-04,56.99,27.27,11.09,4.16,5.44
2025-06-05,57.43,28.84,11.27,4.30,5.50
2025-06-06,57.83,29.20,11.55,4.79,5.90
2025-06-09,57.73,28.98,11.55,4.97,5.80
2025-06-10,59.21,27.69,11.47,5.53,5.96
2025-06-11,59.21,27.71,11.38,5.36,5.56
2025-06-12,60.49,26.66,11.01,4.97,5.41
2025-06-13,59.75,25.90,10.26,4.10,4.39
2025-06-16,60.00,27.74,10.67,3.90,4.62
2025-06-17,60.14,25.71,9.58,2.83,3.67
2025-06-18,59.65,25.71,9.55,2.64,3.28
2025-06-19,60.04,25.24,8.91,2.06,2.37
2025-06-20,62.07,26.94,9.44,1.94,2.52
2025-06-23,64.09,26.12,8.68,1.37,2.13
2025-06-24,64.68,27.60,9.32,2.18,2.98
2025-06-25,61.13,25.58,7.96,0.90,2.18
2025-06-26,61.57,24.94,7.52,0.13,1.82
2025-06-27,60.93,25.50,8.25,0.95,3.15
2025-06-30,60.59,25.48,7.91,0.55,2.63
2025-07-01,61.52,24.49,7.60,0.38,2.67
2025-07-02,60.59,24.75,8.17,0.95,3.35
2025-07-03,61.08,25.68,8.46,0.93,3.39
2025-07-04,56.74,24.55,8.09,0.70,2.99
2025-07-07,55.07,25.22,8.40,0.73,3.21
2025-07-08,54.08,25.33,8.90,1.41,3.90
2025-07-09,54.33,27.44,9.96,1.93,4.79
2025-07-10,53.54,26.59,10.18,2.63,5.42
2025-07-11,53.54,26.60,9.70,1.76,4.25
2025-07-14,56.30,27.32,9.97,2.17,4.27
2025-07-15,54.46,25.95,9.07,1.52,3.73
2025-07-16,57.07,26.32,8.61,-0.01,3.11
2025-07-17,54.46,26.64,9.04,0.38,3.96
2025-07-18,54.94,26.75,8.87,-0.09,3.70
2025-07-21,55.52,27.09,8.72,-0.54,3.38
2025-07-22,56.21,27.25,8.53,-0.69,3.01
2025-07-23,55.70,27.22,9.48,0.48,4.24
2025-07-24,58.62,29.73,10.11,0.91,4.52
2025-07-25,57.51,29.46,9.67,0.34,4.09
2025-07-28,54.92,27.85,9.19,0.27,3.81
2025-07-29,58.23,29.41,9.30,-1.22,3.94
2025-07-30,61.15,30.20,9.38,-1.40,4.12
2025-07-31,62.33,29.71,7.74,-2.84,2.86
2025-08-01,56.25,25.23,5.23,-4.90,0.87
2025-08-04,61.95,27.72,6.67,-3.87,1.64
2025-08-05,61.70,28.40,7.27,-3.61,1.78
2025-08-06,62.58,29.05,7.57,-3.95,1.70
2025-08-07,66.22,28.88,8.18,-3.17,2.54
2025-08-08,69.61,28.83,8.08,-2.90,2.95
2025-08-11,69.16,29.05,8.33,-2.50,3.06
2025-08-12,71.82,29.82,8.78,-2.11,3.04
2025-08-13,71.74,30.70,9.34,-1.27,3.98
2025-08-14,73.18,32.08,10.06,-0.66,4.56
2025-08-15,73.18,33.03,10.53,-0.36,4.88
2025-08-18,71.55,32.09,10.68,0.16,4.81
2025-08-19,73.35,32.62,11.40,0.86,5.78
2025-08-20,75.58,32.99,12.10,1.57,6.28
2025-08-21,75.95,33.49,12.21,1.78,6.35
2025-08-22,75.95,32.69,12.05,1.89,6.53
2025-08-25,73.35,31.16,11.38,1.50,6.01
2025-08-26,71.34,28.69,9.84,0.35,5.03
2025-08-27,71.66,28.73,10.33,0.88,5.43
2025-08-28,71.40,28.10,10.06,0.71,5.52
2025-08-29,70.23,28.09,9.68,0.18,4.81
2025-09-01,68.59,28.77,9.77,0.40,4.92
2025-09-02,67.42,26.94,8.48,-0.80,3.85
2025-09-03,67.32,27.72,8.71,-0.24,4.60
2025-09-04,66.63,29.49,9.54,0.70,5.19
2025-09-05,66.47,28.12,8.75,0.10,4.56
2025-09-08,66.10,29.21,8.80,0.17,4.82
2025-09-09,66.10,29.50,9.10,0.23,4.92
2025-09-10,66.58,29.17,8.83,0.20,4.80
2025-09-11,65.99,30.79,9.58,0.72,5.21
2025-09-12,66.21,30.95,9.35,0.52,5.02
2025-09-15,67.64,31.87,9.77,1.17,5.40
2025-09-16,65.68,30.04,8.67,0.57,4.36
2025-09-17,64.67,28.60,8.22,0.51,4.30
2025-09-18,63.72,28.45,9.24,2.41,5.68
2025-09-19,65.20,29.03,9.36,2.46,5.75
2025-09-22,65.04,28.88,9.18,2.54,5.68
2025-09-23,65.68,27.97,8.81,2.15,5.77
2025-09-24,65.68,27.82,8.53,1.63,5.47
2025-09-25,67.16,28.45,8.63,1.40,5.09
2025-09-26,69.07,29.87,9.42,1.70,5.82
2025-09-29,68.76,29.22,9.53,2.23,6.10
2025-09-30,70.15,30.19,9.72,2.41,6.51
2025-10-01,71.60,30.47,11.09,4.74,8.34
2025-10-02,74.16,29.92,11.60,5.85,9.11
2025-10-03,75.45,29.81,11.53,6.05,9.59
2025-10-06,73.34,28.46,11.48,6.49,9.56
2025-10-07,74.50,28.94,11.60,6.11,9.56
2025-10-08,76.96,30.33,12.31,6.39,10.38
2025-10-09,76.40,30.20,12.02,6.23,9.93
2025-10-10,74.12,29.28,10.87,4.82,8.38
2025-10-13,74.30,28.95,10.96,5.24,8.81
2025-10-14,76.41,30.32,11.29,5.24,8.58
2025-10-15,76.46,29.86,11.84,6.10,9.36
2025-10-16,77.04,30.75,12.90,7.60,10.35
2025-10-17,78.52,29.17,12.18,6.91,9.54
2025-10-20,81.55,30.39,13.10,8.09,10.50
2025-10-21,79.69,30.13,12.92,7.62,10.54
2025-10-22,75.71,29.28,12.42,6.74,10.12
2025-10-23,79.26,30.68,12.73,7.03,10.53
2025-10-24,80.62,30.78,12.61,7.00,10.48
2025-10-27,83.38,31.97,13.05,7.37,10.81
2025-10-28,83.24,32.19,13.20,7.15,10.53
2025-10-29,85.67,32.34,12.86,7.10,10.66
2025-10-30,89.32,33.04,12.58,6.88,10.41
2025-10-31,85.40,31.86,11.70,5.74,9.64
2025-11-03,87.10,33.14,12.06,6.09,9.94
2025-11-04,85.38,33.11,12.56,6.43,9.94
2025-11-05,83.08,33.40,12.68,5.98,10.07
2025-11-06,80.80,32.17,12.18,5.79,9.26
2025-11-07,75.85,30.86,11.69,4.95,8.62
2025-11-10,79.06,33.23,13.13,6.28,10.20
2025-11-11,79.10,34.35,14.95,8.16,11.82
2025-11-12,80.09,35.33,15.64,8.84,12.63
2025-11-13,78.01,34.02,15.02,8.18,11.89
2025-11-14,76.52,31.66,13.53,7.03,10.95
2025-11-17,76.98,32.41,13.45,7.08,10.48
2025-11-18,74.80,30.81,11.97,5.78,8.89
2025-11-19,79.04,31.14,12.17,6.37,8.96
2025-11-20,79.69,31.92,12.45,6.61,9.19
2025-11-21,68.42,30.24,12.51,5.85,8.99
2025-11-24,69.37,30.07,12.02,5.68,8.92
2025-11-25,71.87,31.82,13.13,6.61,9.76
2025-11-26,73.85,34.63,14.30,8.37,10.87
2025-11-27,73.54,34.19,14.00,7.89,10.74
2025-11-28,75.01,34.86,14.30,8.27,11.07
2025-12-01,72.75,33.62,14.10,8.32,11.19
2025-12-02,74.15,34.12,13.69,7.94,11.12
2025-12-03,73.38,35.49,13.73,8.22,11.07
2025-12-04,72.56,35.41,13.89,8.28,11.39
2025-12-05,72.99,34.98,13.59,8.08,11.34
2025-12-08,74.58,35.89,13.33,7.83,11.21
2025-12-09,73.37,35.27,12.99,7.33,10.94
2025-12-10,74.62,35.80,13.52,7.59,11.07
2025-12-11,73.86,35.97,14.26,8.14,11.86
2025-12-12,69.24,34.52,13.66,7.48,11.29
2025-12-15,70.93,36.28,14.57,8.17,12.10
2025-12-16,69.65,35.03,13.79,7.06,11.40
2025-12-17,69.37,34.14,13.80,6.62,11.42
2025-12-18,69.37,35.29,14.16,7.14,12.09
2025-12-19,71.87,35.77,14.48,7.59,12.71
2025-12-22,70.60,35.06,14.01,7.06,12.35
2025-12-23,72.06,35.74,14.59,8.08,12.95
2025-12-24,72.63,35.59,14.56,7.96,12.88
2025-12-29,70.29,35.38,14.67,8.27,13.01
2025-12-30,74.19,37.12,15.49,8.92,13.69
2025-12-31,74.19,37.25,15.52,9.00,13.62
}\strategycomparisondata

\def\firmascoords{}
\def\momcoords{}
\def\ewcoords{}
\def\iwcoords{}
\def\ficoords{}
\pgfplotstableforeachcolumnelement{date}\of\strategycomparisondata\as\plotdate{%
    \pgfplotstablegetelem{\pgfplotstablerow}{firmas_cr}\of\strategycomparisondata\let\firmasval=\pgfplotsretval
    \pgfplotstablegetelem{\pgfplotstablerow}{mom_cr}\of\strategycomparisondata\let\momval=\pgfplotsretval
    \pgfplotstablegetelem{\pgfplotstablerow}{ew_cr}\of\strategycomparisondata\let\ewval=\pgfplotsretval
    \pgfplotstablegetelem{\pgfplotstablerow}{iw_cr}\of\strategycomparisondata\let\iwval=\pgfplotsretval
    \pgfplotstablegetelem{\pgfplotstablerow}{fi_cr}\of\strategycomparisondata\let\fival=\pgfplotsretval
    \edef\firmascoords{\unexpanded\expandafter{\firmascoords}(\plotdate,\firmasval)}%
    \edef\momcoords{\unexpanded\expandafter{\momcoords}(\plotdate,\momval)}%
    \edef\ewcoords{\unexpanded\expandafter{\ewcoords}(\plotdate,\ewval)}%
    \edef\iwcoords{\unexpanded\expandafter{\iwcoords}(\plotdate,\iwval)}%
    \edef\ficoords{\unexpanded\expandafter{\ficoords}(\plotdate,\fival)}%
}

\definecolor{cFirmas}{HTML}{8F1D42}
\definecolor{cMomentum}{HTML}{245682}
\definecolor{cEqualWeight}{HTML}{2E7D32}
\definecolor{cIndexWeight}{HTML}{EF7D16}
\definecolor{cFullIndex}{HTML}{6B3FA0}

\begin{tikzpicture}
\begin{axis}[
  width=\columnwidth,
  height=5.0cm,
  date coordinates in=x,
  xmin=2025-01-05,
  xmax=2025-12-31,
  xtick={2025-01-05,2025-03-01,2025-05-01,
         2025-07-01,2025-09-01,2025-11-01,2025-12-31},
  xticklabels={Jan,Mar,May,Jul,Sep,Nov,Dec},
  ymin=-15, ymax=100,
  ytick={0,20,40,60,80},
  ylabel={Return (\%)},
  tick label style={font=\footnotesize},
  label style={font=\footnotesize},
  ymajorgrids=true,
  grid style={gray!25},
  axis line style={gray!60},
  every axis plot/.append style={no marks},
  legend columns=5,
    legend style={
      at={(0.5,1.01)},
      anchor=south,
      draw=none,
      font=\footnotesize,
      column sep=1pt,
      inner sep=1pt
    },
    legend image code/.code={
      \draw[#1] (0cm,0cm) -- (0.3cm,0cm);
    },
]
\addplot[cFirmas, line width=1.2pt]
  coordinates {\firmascoords};
\addlegendentry{FIRMAS}

\addplot[cMomentum, densely dashed, line width=0.9pt]
  coordinates {\momcoords};
\addlegendentry{\texttt{MOM}}

\addplot[cEqualWeight, dashdotted, line width=0.8pt]
  coordinates {\ewcoords};
\addlegendentry{\texttt{EW}}

\addplot[cIndexWeight, densely dotted, line width=0.8pt]
  coordinates {\iwcoords};
\addlegendentry{\texttt{IW}}

\addplot[cFullIndex, loosely dotted, line width=1pt]
  coordinates {\ficoords};
\addlegendentry{\texttt{FI}}

\addplot[gray, dashed, thin, forget plot]
  coordinates {(2025-01-05,0) (2025-12-31,0)};

\end{axis}
\end{tikzpicture}
\caption{\textbf{Cumulative Returns in 2025.} Daily gross cumulative returns of FIRMAS and the four benchmarks.}
\label{fig:strategy_comparison}
\end{figure}

\paragraph{Temporal Robustness.}
Figure~\ref{fig:strategy_comparison} shows FIRMAS above \texttt{MOM} by +36.94~pp in gross \texttt{CR} over 2025. The gap reaches +35.11~pp in the first half (60.59\% versus 25.48\%) but becomes $-0.91$~pp in the second (8.47\% against 9.38\%). We drop one month at a time and compound the remaining daily returns. The gap stays positive in all 12 cases, from +19.93~pp without March to +50.33~pp without November (Appendix~\ref{app:monthly_returns}). Excluding January yields 44.33\% for FIRMAS and 22.77\% for \texttt{MOM}, though these return-based exclusions cannot establish the stability of the underlying signals.

\paragraph{Net Returns and Inference Costs.}
At the Q4 2025 European institutional average fee of 26.97 bps per traded leg~\cite{ccmr2026tradethrough}, net \texttt{CR} is 58.03\% for FIRMAS and 34.18\% for \texttt{MOM}. Fees cut gross \texttt{CR} by 16.16~pp and 3.07~pp, respectively. FIRMAS's +23.85~pp net \texttt{CR} advantage reverses at 100 bps, where \texttt{MOM} exceeds FIRMAS by 5.11~pp (Table~\ref{tab:cost_grid}). FIRMAS's turnover is 5.3 times \texttt{MOM}'s (55.49 versus 10.44), consistent with its high portfolio concentration. That extra trading raises costs and reduces net \texttt{CR}. FIRMAS's net \texttt{CR} remains above that of \texttt{MOM} for fees below the estimated break-even level of 85.38 bps, a threshold well above the reference fee.

Across all layers, LLM inference costs total EUR 21.91 over 2025, an average of EUR 0.03 per brief (Appendix~\ref{app:costs}). Net \texttt{CR} excludes them.

\begin{table}[htbp]
\centering
\footnotesize
\setlength{\tabcolsep}{4pt}
\begin{tabular}{@{}lrrrrr@{}}
\toprule
\textbf{Fee (bps)} & \textbf{26.97} & \textbf{50} & \textbf{70} & \textbf{80} & \textbf{100} \\
\midrule
FIRMAS & \cellcolor{darkgreen}\textbf{58.03} & \cellcolor{darkgreen}\textbf{45.36} & \cellcolor{darkgreen}\textbf{35.15} & \cellcolor{darkgreen}\textbf{30.30} & 21.09 \\
\texttt{MOM} & 34.18 & 31.62 & 29.42 & 28.34 & \cellcolor{darkgreen}\textbf{26.20} \\
$\Delta$ (pp) & +23.85 & +13.75 & +5.72 & +1.96 & $-$5.11 \\
\bottomrule
\end{tabular}
\caption{\textbf{Transaction Cost Sensitivity.} Net \texttt{CR} (\%) by fee in bps, with $\Delta$ giving FIRMAS minus \texttt{MOM} in pp. Green cells mark the higher net \texttt{CR} at each fee.}
\label{tab:cost_grid}
\end{table}

\subsection{Robustness and Controls}
\label{subsec:results_robustness}

\paragraph{Sampling Seeds.}
We rerun seeds 1--5 with the data, allocation rules, and market path fixed, using seed~42 as the reference. FIRMAS outperforms \texttt{MOM} on gross and net \texttt{CR}, \texttt{SR}, and \texttt{SOR} for every additional seed. Its \texttt{VOL} ranges from 18.31\% to 22.64\% across these runs, all below 25\% (Appendix~\ref{app:seed_sensitivity}). Mean \texttt{CR} across these seeds reaches 62.46\% gross and 49.66\% net, exceeding \texttt{MOM} by 25.21~pp and 15.48~pp. The margin varies across runs, but FIRMAS remains above \texttt{MOM} in every run. Seed~42 yields the highest gross and net \texttt{CR}.

\paragraph{Allocation Rule Sensitivity.}
We replay the deterministic allocator on the same briefs (Appendix~\ref{app:rule_replays}). At seed~42, eligibility for non-\texttt{NEUTRAL}, \texttt{UNFAVORABLE}, \texttt{FAVORABLE}, and \texttt{NEUTRAL} stocks yields 97.54\%, 85.22\%, 74.19\%, and 15.77\% gross \texttt{CR}, versus \texttt{MOM}'s 37.25\%. If no stock qualifies, the hold rule keeps holdings fixed. The momentum fallback variant instead equal-weights the top five, including \texttt{NEUTRAL} or \texttt{UNFAVORABLE} stocks. Its gross \texttt{CR} is higher (74.56\%), but its higher \texttt{TUR} (85.59 versus 55.49) is associated with a lower net \texttt{CR} (49.70\% versus FIRMAS's 58.03\%).

Among rules excluding \texttt{NEUTRAL}, \texttt{FAVORABLE} has the lowest gross \texttt{CR}, but non-\texttt{NEUTRAL} and \texttt{UNFAVORABLE} still have a higher net \texttt{CR}. Their \texttt{TUR} is higher, 108.13 and 67.02 versus 55.49. Across seeds 1--5, \texttt{FAVORABLE} exceeds non-\texttt{NEUTRAL} and \texttt{UNFAVORABLE} on mean net \texttt{CR} by 9.88 and 8.25~pp, respectively. It outperforms \texttt{NEUTRAL} on gross and net \texttt{CR}, \texttt{SR}, and \texttt{SOR} across seeds, and has lower \texttt{VOL} and higher net \texttt{CR}, \texttt{SR}, and \texttt{SOR} than \texttt{UNFAVORABLE} in every seed. After transaction costs, no other rule has a higher mean net \texttt{CR} across seeds, supporting the pre-specified \texttt{FAVORABLE}-only selection.

\paragraph{Universe and Filter Sensitivity.}
We fix the committee signals, market path, and allocation rule. We then replay the deterministic allocator, varying only the stock universe and momentum filter width $k$. At $k=5$, FIRMAS outperforms \texttt{MOM} when any one of the 15 stocks is excluded. Gross and net \texttt{CR} gains span 16.04--75.28~pp and 9.63--60.09~pp. FIRMAS has a higher Sharpe ratio in 14 of the 15 exclusions (Appendix~\ref{app:loso}).

FIRMAS outperforms \texttt{MOM}$_k$ for $k\geq5$ by 20.04--65.97~pp in gross \texttt{CR}. \texttt{MOM}$_k$ has the higher gross \texttt{CR} for every $k<5$ (Appendix~\ref{app:momentum_sensitivity}). Within this narrower range, both portfolios stay below the 25\% ceiling only at $k=3$ and $k=4$. Despite their higher gross \texttt{CR}, these momentum-only baselines lack the evidence links that make FIRMAS's allocations traceable. FIRMAS averages 1.10 holdings, with 20.82\% volatility below the ceiling. At $k=1$, \texttt{MOM}$_1$ reaches 118.35\% gross \texttt{CR} but exceeds the ceiling at 28.28\% volatility. With FIRMAS fixed at $k=5$, its 74.19\% gross \texttt{CR} exceeds all 14 admissible \texttt{MOM}$_k$ baselines for $k=2$--$15$ by at least +34.61~pp.

\paragraph{Placebo Controls.}
Among the five momentum candidates, FIRMAS's committee-signal assignment shows lower risk relative to 1,000 random weekly permutations. Sharpe (2.65 versus 1.22, $p=0.034$) and Sortino (3.88 versus 1.77, $p=0.042$) exceed twice their placebo means, with both comparisons significant (Appendix~\ref{app:signal_diagnostics}). Volatility is lower (20.82\% versus 24.30\%) but nonsignificant at 5\% ($p=0.051$). The gross \texttt{CR} advantage is nonsignificant at 5\% (74.19\% versus 34.87\% placebo mean, 94.7th percentile, $p=0.054$). Timing alone is not a sufficient explanation. Rebalancing \texttt{MOM} on FIRMAS's dates yields 36.71\% gross \texttt{CR} versus 37.25\% originally. Random-selection differences are nonsignificant (FIRMAS's 87.9th and 93.5th percentiles, $p=0.122$ and $0.070$, Appendix~\ref{app:signal_diagnostics}).

\section{Ablation Study}
\label{sec:ablation}

\paragraph{Variants.}
Eight LLM ablations use seed~42 with FIRMAS's frozen \texttt{L0} data, deterministic allocator, and universe held fixed. \emph{No Evidence Guardrails} removes \texttt{EG1}, \texttt{EG2}, and their warnings. \emph{No Committee Memory} removes the previous brief from deliberation. \emph{No Investment Directors} sends analyst notes directly to the committee, bypassing synthesis reports. \emph{No ESG/Controversy} removes the sustainability and controversy analysts. \emph{Senior Equity PM Only} replaces the committee with one member. \emph{Monolithic} replaces the 14 agents with one agent accessing all data sources and tools. \emph{Quantitative Only} and \emph{Qualitative Only} restrict committee inputs to \texttt{quant\_risk} and \texttt{context}/\texttt{corporate\_report}, respectively. Two rule-based variants exclude LLMs. \emph{No-LLM News Salience} equal-weights momentum top-five stocks with at least one retrieved article. \emph{No-LLM Quant Rule} equal-weights the top five by 12--1 momentum divided by annualized volatility, whereas \texttt{MOM} ranks raw momentum.

\paragraph{Ablation Results.}
FIRMAS has the highest gross \texttt{CR} (74.19\%) and Sharpe (2.65), and every variant stays under the 25\% volatility ceiling (Table~\ref{tab:ablation_perf}). The largest LLM-based gross \texttt{CR} decreases come from \emph{Monolithic} at $-39.86$~pp, \emph{No Evidence Guardrails} at $-39.43$, and \emph{No Committee Memory} at $-38.88$. \emph{Monolithic} achieves the lowest LLM-based gross \texttt{CR} at 34.33\% even though it issues 337 \texttt{FAVORABLE} signals against FIRMAS's 88. FIRMAS and \emph{Qualitative Only} each produce 88 \texttt{FAVORABLE} signals, yet their gross \texttt{CR} gap reaches 34.47~pp. \emph{Quantitative Only} achieves the gross \texttt{CR} closest to FIRMAS at 70.83\%, though with higher volatility and lower Sharpe and Sortino ratios. FIRMAS draws on all three reports and outperforms both restricted variants. \emph{Senior Equity PM Only} has lower gross \texttt{CR} and Sharpe than FIRMAS but the highest Sortino. The rule-based baselines have lower gross \texttt{CR} and Sharpe. \emph{No-LLM Quant Rule} records the lowest gross \texttt{CR}, volatility at 15.45\%, and maximum drawdown at 10.45\%. The results suggest that the observed performance gains are associated with complementarity among agents.

\begin{table}[htbp]
\centering
\footnotesize
\setlength{\tabcolsep}{1pt}
\begin{tabular}{@{}l@{\hspace{8pt}}rrrrrr@{}}
\toprule
\textbf{Variant} & \textbf{FAV}
& \textbf{CR} & \textbf{VOL}
& \textbf{SR} & \textbf{SOR}
& \textbf{MDD} \\
\midrule
FIRMAS
& 88 & \cellcolor{darkgreen}\textbf{74.19} & 20.82
& \cellcolor{darkgreen}\textbf{2.65} & 3.88 & 11.04 \\
\midrule
Quantitative Only
& 95 & 70.83 & 23.58 & 2.28 & 3.53 & 11.93 \\
Senior Equity PM Only
& 183 & 63.61 & 18.82 & 2.58
& \cellcolor{darkgreen}\textbf{3.97} & 11.23 \\
No Investment Directors
& 164 & 50.37 & 20.42 & 1.98 & 3.01 & 15.30 \\
No ESG/Controversy
& 71 & 46.41 & 17.53 & 2.12 & 3.16 & 11.56 \\
Qualitative Only
& 88 & 39.72 & 20.83 & 1.59 & 2.18 & 16.25 \\
No Committee Memory
& 77 & 35.31 & 21.81 & 1.39 & 1.88 & 16.54 \\
No Evidence Guardrails
& 96 & 34.76 & 21.17 & 1.40 & 1.95 & 16.32 \\
Monolithic
& 337 & 34.33 & 19.87 & 1.47 & 1.92 & 16.88 \\
\midrule
No-LLM News Salience
& --- & 34.25 & 17.29 & 1.65 & 2.27 & 14.60 \\
No-LLM Quant Rule
& --- & 30.48 & \cellcolor{darkgreen}\textbf{15.45}
& 1.65 & 2.29 & \cellcolor{darkgreen}\textbf{10.45} \\
\bottomrule
\end{tabular}
\caption{\textbf{Ablation Results.} Seed~42. FAV denotes \texttt{FAVORABLE} counts. Green cells mark best values.}
\label{tab:ablation_perf}
\end{table}

\section{Conclusion}

FIRMAS's evidence-grounded multi-agent review system improves equity allocation in the 2025 backtest by combining quantitative and fundamental analysis. Its \texttt{FAVORABLE} signals give selection among the five momentum candidates a defensive tilt. Evidence guardrails flag 7.1\% of notes and 13.3\% of reports, while unsupported verdicts rise from 2.1\% to 10.6\%. Their warnings remain traceable for human review. Removing the guardrails or replacing FIRMAS with \emph{Monolithic} yields the largest gross return losses in LLM-based ablations.

The deterministic rule turns these signals into portfolio weights and supports replay under alternative rules. Cumulative returns are 74.19\% gross and 58.03\% net of transaction costs for FIRMAS, against 37.25\% and 34.18\% for \texttt{MOM}. FIRMAS also has higher Sharpe and Sortino ratios than every benchmark. Placebo comparisons show significant gains in both ratios, but nonsignificant gross-return and volatility differences at 5\%. Inference costs average EUR 0.03 per brief, suggesting that evidence-grounded review is feasible at scale. Every allocation decision remains traceable to its sources.

\section{Future Work}

We plan to return documents flagged by evidence guardrails to producing agents for iterative revision and to assign a distinct LLM to each committee member~\cite{wang2025mixture}. A \emph{flexible} investment mandate across asset classes is also planned.

\section*{Limitations}

\paragraph{Evaluation Scope.}
Our evaluation covers 15 European large-cap stocks for one year on a single market path. Whether the results generalize to other periods, market conditions, or configurations remains unknown.

\paragraph{Retrospective Evaluation.}
Future information can leak through model knowledge and retrieved sources. Date filters mitigate look-ahead bias but cannot eliminate it. The pre-training cutoff is in January 2025, and its exact day is unknown. Early January may therefore overlap Gemma~4's training window. Non-EUR prices, including opening prices, convert to EUR at same-day closing rates. The backtest nevertheless executes trades at the first open shared by all stocks on rebalance days.

\paragraph{Portfolio Robustness.}
FIRMAS averages 1.10 holdings and applies no explicit concentration constraint. Allocator-level stock exclusions and seed evaluations reuse one market path, and the exclusions keep committee signals unchanged. They do not establish results for other market data. Ablations use one sampling seed. Because the allocator has no sustainability preference, the evaluation cannot test whether signals favor greener companies.

\paragraph{Risk Interpretation.}
We specified the top-five tercile, \texttt{FAVORABLE} eligibility, and the 25\% volatility ceiling before inspecting the 2025 results. The ceiling is based on realized volatility over the full period and does not establish regulatory compliance for the portfolio.

\paragraph{Evidence Quality.}
Evidence guardrails check each document's claims against the provided evidence and assign one verdict per document. They do not measure factual accuracy or what share of claims is unsupported within a document.

\section*{Ethical Considerations}

FIRMAS runs without human intervention so we can evaluate what multi-agent investment review can and cannot do. Production deployment is intended solely for decision support. Investment managers retain oversight, decision authority, and full accountability. FIRMAS will not autonomously execute trades. Evidence guardrails do not replace human oversight. News articles and market data remain under their publishers' copyright.

\bibliography{custom}

\appendix
\raggedbottom
\captionsetup{singlelinecheck=false}

\section{Technical Reproducibility}
\label{app:implementation}

\paragraph{Model Configuration.} OpenRouter serves \texttt{google/gemma-4-31b-it} for query templates at temperature 0. Agents use the same model at temperature 1.0, top-$p$ 0.95, and top-$k$ 64, with \texttt{thinking} disabled. Guardrails use \texttt{lrsbrgrn/HalluGuard-Qwen3-4B} at temperature 0.6, top-$p$ 0.95, and top-$k$ 20, with \texttt{thinking} enabled. Sustainability classification uses \texttt{lrsbrgrn/LetzSDG-1.0}, and embedding uses \texttt{MongoDB/mdbr-leaf-ir}. The seed is 42.

\newpage

\begin{algorithm}[H]
\caption{Universe Selection}
\label{alg:universe}
\begin{algorithmic}[1]
\Require index constituents with weights $w_i$, country, sector, sub-industry, and seed~42
\Ensure selection $S$, $|S|=15$
\State sort constituents by decreasing $w_i$, breaking ties by ticker; split the $N$ names into three weight groups $G_1,G_2,G_3$ at ranks $\mathrm{round}(N/3)$ and $\mathrm{round}(2N/3)$ (sizes $17/16/17$ for $N=50$); set quota $k=5$ per group
\Function{$J$}{$S$}
  \State $u \gets \mathrm{uncovered}(S)$: number of country or sector categories with no stock in $S$
  \State $d \gets \max_c |q_c(S)-q_c|$ rounded to 12 decimal places, where $q_c$ is the index weight share of category $c$ and $q_c(S)$ its share within $S$ (share $=$ sum of $w_i$ over the category / sum over the set)
  \State $g \gets$ number of distinct sub-industries covered by $S$
  \State \Return $(u, d, -g, \operatorname{sort}(S))$ \Comment{lexicographic; smaller is better}
\EndFunction
\State $S^\star \gets \emptyset$
\For{$r = 1,\dots,256$}
  \If{$r = 1$}
    \State $S \gets$ the $k$ highest-weight names of each group $G_g$
  \Else
    \State $S \gets$ $k$ names drawn uniformly without replacement from each group $G_g$ (with seed~42)
  \EndIf
  \For{$s = 1,\dots,100$}
    \State $S' \gets \arg\min_{T \in \mathcal{N}(S)} J(T)$ \Comment{$\mathcal{N}(S)=\{S\}$ and all same-group single swaps of $S$}
    \If{$J(S') \ge J(S)$}
      \State \textbf{break}
    \EndIf
    \State $S \gets S'$
  \EndFor
  \If{$S^\star = \emptyset$ \textbf{or} $J(S) < J(S^\star)$}
    \State $S^\star \gets S$
  \EndIf
\EndFor
\If{$J(S^\star)$ has an uncovered country or sector}
  \State \textbf{error} \Comment{no constraint is relaxed}
\EndIf
\State \Return $S^\star$
\end{algorithmic}
\end{algorithm}

\section{Performance Metrics}
\label{app:metrics}

Daily returns $r_t$ and the risk-free rate $f_t$ (\texteuro{}STR) span $t=1,\dots,T$. Portfolio value is $W_t=\prod_{s\le t}(1+r_s)$, with $W_0=1$. Volatility and ratios use 252-day annualization.

\paragraph{Cumulative Return.} Total gain over the period, computed by compounding daily portfolio returns from the initial value of one and subtracting one from the final value. Higher values indicate better performance over the full backtest.
\begin{equation}
\text{CR} = W_T - 1
\end{equation}

\paragraph{Annualized Volatility.} Daily return dispersion scaled to a year. Lower values indicate lower risk.
\begin{equation}
\text{VOL} = \sqrt{252}\,\operatorname{sd}(r_t)
\end{equation}

\paragraph{Maximum Drawdown.} The largest decline from a peak to a later trough in portfolio value over the period. Lower values indicate smaller losses from the preceding peak.
\begin{equation}
\text{MDD} = \max_t\left(1-\frac{W_t}{\max_{s\le t} W_s}\right)
\end{equation}

\paragraph{Sharpe Ratio.} Mean excess return over the risk-free rate per unit of total volatility, annualized from daily returns. Higher values indicate better risk-adjusted performance.
\begin{equation}
\text{SR} = \sqrt{252}\,\frac{\operatorname{mean}(r_t-f_t)}{\operatorname{sd}(r_t-f_t)}
\end{equation}

\paragraph{Sortino Ratio.} Mean excess return per unit of downside deviation. Higher is better. Only losses below the risk-free rate are penalized.
\begin{equation}
\text{SOR} = \sqrt{252}\,\frac{\operatorname{mean}(r_t-f_t)}{\sqrt{\operatorname{mean}\big(\min(r_t-f_t,0)^2\big)}}
\end{equation}

\paragraph{Turnover.} Traded value relative to initial capital. Sum purchases $P_t$ and sales $S_t$ at $t$ over the rebalance dates $\mathcal{R}$, then divide by the initial value $V_0=1$. Lower values indicate less trading and lower transaction costs at a given fee.
\begin{equation}
\text{TUR} = \frac{1}{V_0}\sum_{t\in\mathcal{R}}(P_t+S_t).
\end{equation}

\section{Brief Quality Assessment}
\label{app:brief_quality}

\begin{table}[H]
\centering
\footnotesize
\setlength{\tabcolsep}{2pt}
\begin{tabular}{@{}lrrrrr@{}}
\toprule
\textbf{Direction} & $\boldsymbol{N}$ & \textbf{Rel.} & \textbf{Coh.} & \textbf{Con.} & \textbf{Flu.} \\
\midrule
\texttt{FAVORABLE} & 88 & 4.00 & 3.98 & 4.01 & 3.00 \\
\texttt{NEUTRAL} & 465 & 3.94 & 3.71 & 3.90 & 3.00 \\
\texttt{UNFAVORABLE} & 242 & 3.99 & 3.76 & 3.76 & 3.00 \\
\midrule
Overall & 795 & 3.96 & 3.75 & 3.87 & 3.00 \\
\bottomrule
\end{tabular}
\caption{\textbf{Brief Quality by Signal.} Rel., Coh., Con., Flu. denote Relevance, Coherence, Consistency, Fluency. Mean G-Eval scores use 1--5, except Fluency at 1--3.}
\label{tab:brief_quality_direction}
\end{table}

\section{Guardrail Verdicts}
\label{app:guardrail_verdicts}

\subsection{Verdicts by Document Type}

\begin{table}[H]
\centering
\footnotesize
\setlength{\tabcolsep}{0.5pt}
\begin{tabular}{@{}lrrrrr@{}}
\toprule
\textbf{Document} & \textbf{Grnd.} & \textbf{Contr.}
& \textbf{Unsup.} & \textbf{Unsup.\%} & \textbf{Flagged} \\
\midrule
\multicolumn{6}{@{}l}{\textit{EG1: Analyst Notes}} \\
Industry & 673 & 25 & 22 & 3.1\% & 6.5\% \\
Macroeconomics & 46 & 6 & 1 & 1.9\% & 13.2\% \\
Company & 518 & 33 & 13 & 2.3\% & 8.2\% \\
Sustainability & 688 & 29 & 32 & 4.3\% & 8.1\% \\
Controversy & 269 & 15 & 4 & 1.4\% & 6.6\% \\
Quantitative & 736 & 51 & 8 & 1.0\% & 7.4\% \\
Market Risk & 751 & 39 & 5 & 0.6\% & 5.5\% \\
\textbf{EG1 Total} & \textbf{3,681} & \textbf{198}
& \textbf{85} & \textbf{2.1\%} & \textbf{7.1\%} \\
\midrule
\multicolumn{6}{@{}l}{\textit{EG2: Synthesis Reports}} \\
Context & 663 & 20 & 59 & 8.0\% & 10.6\% \\
Corporate & 609 & 22 & 152 & 19.4\% & 22.2\% \\
Quant/Market Risk & 740 & 21 & 34 & 4.3\% & 6.9\% \\
\textbf{EG2 Total} & \textbf{2,012} & \textbf{63}
& \textbf{245} & \textbf{10.6\%} & \textbf{13.3\%} \\
\midrule
\textbf{Overall} & \textbf{5,693} & \textbf{261}
& \textbf{330} & \textbf{5.3\%} & \textbf{9.4\%} \\
\bottomrule
\end{tabular}
\caption{\textbf{Guardrail Verdicts.} Grnd., Contr., Unsup. denote \texttt{grounded}, \texttt{contradicted}, \texttt{unsupported} counts. Flagged sums Contr. and Unsup. shares.}
\label{tab:guardrails}
\end{table}

\subsection{Blind Double-LLM Evaluation}
\label{app:blind_audit}

\begin{table}[H]
\centering
\footnotesize
\setlength{\tabcolsep}{1pt}
\begin{tabularx}{\columnwidth}{@{}>{\raggedright\arraybackslash}X>{\centering\arraybackslash}p{0.11\columnwidth}>{\centering\arraybackslash}p{0.08\columnwidth}>{\centering\arraybackslash}p{0.19\columnwidth}>{\centering\arraybackslash}p{0.18\columnwidth}@{}}
\toprule
\textbf{Comparison} & \textbf{Agree.} & \textbf{$\kappa$} & \textbf{95\% CI} & \textbf{\texttt{Grounded} Agrmnt.} \\
\midrule
DeepSeek / GLM & 86.4\% & 0.55 & 0.50--0.60 & 91.4\% \\
\midrule
DeepSeek / HalluGuard & 76.6\% & 0.45 & 0.40--0.49 & 97.3\% \\
GLM / HalluGuard & 78.5\% & 0.51 & 0.47--0.55 & 97.1\% \\
\bottomrule
\end{tabularx}
\caption{\textbf{Blind Double-LLM Evaluation.} Class-stratified sample ($n=1{,}571$). Agree. is the same-verdict percentage, and $\kappa$ is Cohen's kappa.}
\label{tab:blind_audit}
\end{table}

\subsection{Per-Class Agreement}

\begin{table}[H]
\centering
\footnotesize
\setlength{\tabcolsep}{3pt}
\begin{tabular}{@{}lccc@{}}
\toprule
\textbf{Comparison} & \textbf{Grnd.} & \textbf{Unsup.} & \textbf{Contr.} \\
\midrule
DeepSeek / GLM & 91.4\% & 64.8\% & 46.6\% \\
DeepSeek / HalluGuard & 97.3\% & 53.9\% & 18.9\% \\
GLM / HalluGuard & 97.1\% & 57.4\% & 27.8\% \\
\bottomrule
\end{tabular}
\caption{\textbf{Per-Class Agreement.} Agreement within \texttt{grounded}, \texttt{unsupported}, and \texttt{contradicted} classes for each comparison, abbreviated Grnd., Unsup., Contr.}
\label{tab:blind_audit_class}
\end{table}

\section{Signal Diagnostics}
\label{app:signal_diagnostics}

\subsection{Signal Distribution and Eligibility}

\begin{table}[H]
\centering
\small
\setlength{\tabcolsep}{4pt}
\begin{tabular}{@{}lrr@{}}
\toprule
\textbf{Committee signal} & \textbf{Universe} & \textbf{\texttt{MOM}} \\
\midrule
\texttt{FAVORABLE} & 88 (11.1\%) & 34 (12.8\%) \\
\texttt{NEUTRAL} & 465 (58.5\%) & 188 (70.9\%) \\
\texttt{UNFAVORABLE} & 242 (30.4\%) & 43 (16.2\%) \\
Total & 795 & 265 \\
\midrule
\textbf{Eligible stocks ($|Q_t|$)} & \textbf{Weeks} & \textbf{Share} \\
\midrule
0, hold rule & 23 & 44.2\% \\
1 & 24 & 46.2\% \\
2 & 5 & 9.6\% \\
At least one & 29 & 55.8\% \\
\bottomrule
\end{tabular}
\caption{\textbf{Signal Distribution and Eligibility.} Signal counts span 53 collection windows for the full universe and momentum candidates. Eligibility shares cover the backtest weeks and the hold rule.}
\label{tab:signal_distribution}
\end{table}

\subsection{Signal-Permutation Placebo}

\begin{table}[H]
\centering
\footnotesize
\setlength{\tabcolsep}{4pt}
\begin{tabular}{lrrrr}
\toprule
\textbf{Metric} & \textbf{FIRMAS} & \textbf{PLC}
& \textbf{Pctl.} & \boldmath$p$ \\
\midrule
\texttt{CR} (\%) $\uparrow$ & 74.19 & 34.87 & 94.7 & 0.054 \\
\texttt{SR} $\uparrow$ & 2.65 & 1.22 & 96.7 & 0.034 \\
\texttt{VOL} (\%) $\downarrow$ & 20.82 & 24.30 & 95.0 & 0.051 \\
\texttt{MDD} (\%) $\downarrow$ & 11.04 & 16.36 & 90.1 & 0.100 \\
\texttt{SOR} $\uparrow$ & 3.88 & 1.77 & 95.9 & 0.042 \\
\bottomrule
\end{tabular}
\caption{\textbf{Signal-Permutation Placebo.} PLC denotes the placebo mean, Pctl. the FIRMAS percentile among 1{,}000 paths, and $p$ the one-sided Monte Carlo $p$-value.}
\label{tab:placebo}
\end{table}

\subsection{Random Selection and Schedule Controls}

\begin{table}[H]
\centering
\footnotesize
\setlength{\tabcolsep}{2pt}
\begin{tabular}{@{}lcc@{}}
\toprule
\textbf{Control} & \textbf{Mean \texttt{CR}} & \textbf{Pctl.\ / $p$} \\
\midrule
Random top-1 (1{,}000 trials) & 38.63 & 87.9 / 0.122 \\
Matched random (200 trials) & -- & 93.5 / 0.070 \\
\midrule
\multicolumn{3}{@{}l}{\textit{Schedule control (deterministic)}} \\
\texttt{MOM} on FIRMAS's dates & 36.71 & -- \\
\bottomrule
\end{tabular}
\caption{\textbf{Random Selection and Schedule Controls.} Mean \texttt{CR} is the gross return, 74.19\% for FIRMAS. Pctl. is the FIRMAS percentile among random selections. $p$ is the one-sided Monte Carlo $p$-value. The schedule control is deterministic.}
\label{tab:random_controls}
\end{table}

\section{Portfolio Concentration}
\label{app:concentration}

\begin{table}[H]
\centering
\small
\setlength{\tabcolsep}{4pt}
\begin{tabular}{lrr}
\toprule
\textbf{Metric} & \textbf{FIRMAS} & \textbf{\texttt{MOM}} \\
\midrule
Mean holding count & 1.10 & 5.00 \\
Single-stock days & 228 / 254 & 0 / 254 \\
Mean HHI & 0.949 & 0.200 \\
Mean effective holdings & 1.10 & 5.00 \\
\midrule
Weeks with empty $Q_t$ & 23 / 52 & -- \\
Mean holding period (weeks) & 2.6 & -- \\
Max. per-stock holding span (weeks) & 10 & -- \\
Rebalances & 20 & 52 \\
Cumulative \texttt{TUR} & 55.49 & 10.44 \\
\bottomrule
\end{tabular}
\caption{\textbf{Portfolio Concentration.} Metrics over 254 trading days in 2025. HHI is the Herfindahl--Hirschman Index. \texttt{TUR} is cumulative turnover from purchases and sales relative to initial capital.}
\label{tab:concentration}
\end{table}

\section{Temporal Robustness}
\label{app:monthly_returns}

\begin{table}[H]
\centering
\small
\setlength{\tabcolsep}{4pt}
\begin{tabular}{@{}lrrr@{}}
\toprule
\textbf{Period} & \textbf{FIRMAS (\%)}
& \textbf{\texttt{MOM} (\%)} & $\boldsymbol{\Delta}$ \textbf{(pp)} \\
\midrule
Full year & 74.19 & 37.25 & +36.94 \\
H1 (Jan--Jun) & 60.59 & 25.48 & +35.11 \\
H2 (Jul--Dec) & 8.47 & 9.38 & $-$0.91 \\
\midrule
\multicolumn{4}{@{}l}{\textit{Leave-one-month-out (excluded month)}} \\
January & 44.33 & 22.77 & +21.55 \\
February & 60.60 & 30.38 & +30.21 \\
March & 52.94 & 33.01 & +19.93 \\
April & 63.73 & 35.95 & +27.78 \\
May & 74.32 & 33.04 & +41.28 \\
June & 71.95 & 38.35 & +33.60 \\
July & 72.33 & 32.78 & +39.55 \\
August & 66.10 & 38.98 & +27.12 \\
September & 74.27 & 35.04 & +39.23 \\
October & 59.86 & 35.51 & +24.35 \\
November & 84.53 & 34.20 & +50.33 \\
December & 75.01 & 34.86 & +40.15 \\
\bottomrule
\end{tabular}
\caption{\textbf{Subperiod and Leave-One-Month-Out Returns.} Gross 2025 returns for the full year, both half-year periods, and each leave-one-month-out exclusion. $\Delta$ is FIRMAS minus \texttt{MOM} in pp.}
\label{tab:leave_one_month_out}
\end{table}

\section{Cost Details}
\label{app:costs}

\begin{table}[H]
\centering
\small
\setlength{\tabcolsep}{3pt}
\begin{tabular}{@{}lrrrr@{}}
\toprule
& \multicolumn{3}{c}{\textbf{Tokens (M)}} & \\
\cmidrule(lr){2-4}
\textbf{Layer} & \textbf{Input} & \textbf{Output}
& \textbf{Total} & \textbf{EUR} \\
\midrule
Investment Analysts (L1A) & 71.3 & 17.2 & 88.4 & 11.78 \\
Guardrails (EG1) & 22.2 & 2.2 & 24.3 & 2.68 \\
Investment Directors (L1B) & 20.3 & 3.5 & 23.8 & 2.92 \\
Guardrails (EG2) & 9.1 & 1.0 & 10.0 & 1.13 \\
Committee (L2) & 27.7 & 2.8 & 30.5 & 3.40 \\
\midrule
Total & 150.5 & 26.6
& 177.1 & 21.91 \\
\bottomrule
\end{tabular}
\caption{\textbf{LLM Inference Costs.} 795 briefs, token counts in millions (M), and EUR amounts converted at EUR/USD 1.10. Input tokens cost USD 0.10 per million, and output tokens cost USD 0.34 per million.}
\label{tab:inference_costs}
\end{table}

\section{Sampling-Seed Sensitivity}
\label{app:seed_sensitivity}

\begin{table}[H]
\centering
\footnotesize
\setlength{\tabcolsep}{2pt}
\begin{tabular}{@{}lrrrrrr@{}}
\toprule
\textbf{Run} & \textbf{\texttt{CR}} & \textbf{\texttt{VOL}}
& \textbf{\texttt{SR}} & \textbf{\texttt{SOR}} & \textbf{\texttt{MDD}}
& \textbf{Net \texttt{CR}} \\
\midrule
FIRMAS & 74.19 & 20.82 & 2.65 & 3.88 & 11.04 & 58.03 \\
\texttt{MOM} & 37.25 & 15.54 & 1.96 & 2.81 & 9.92 & 34.18 \\
\midrule
Seed 1 & 64.75 & 22.64 & 2.21 & 3.30 & 12.43 & 52.79 \\
Seed 2 & 52.67 & 18.31 & 2.27 & 3.38 & 10.12 & 40.40 \\
Seed 3 & 67.69 & 19.71 & 2.59 & 3.70 & 10.85 & 54.76 \\
Seed 4 & 57.73 & 20.23 & 2.23 & 3.23 & 14.81 & 42.72 \\
Seed 5 & 69.45 & 19.57 & 2.66 & 3.94 & 9.92 & 57.64 \\
\midrule
Mean (1--5) & 62.46 & 20.09 & 2.39 & 3.51 & 11.63 & 49.66 \\
\bottomrule
\end{tabular}
\caption{\textbf{Sampling-Seed Sensitivity.} Gross \texttt{CR} and net \texttt{CR} in percent at 26.97 bps per traded leg for the FIRMAS reference run, the \texttt{MOM} benchmark, and each additional seed. The final row averages only the seeds.}
\label{tab:seed_sensitivity}
\end{table}

\section{Momentum Filter Sensitivity}
\label{app:momentum_sensitivity}

\begin{table}[H]
\centering
\small
\setlength{\tabcolsep}{3pt}
\begin{tabular}{rrrrrr}
\toprule
& \multicolumn{2}{c}{\textbf{FIRMAS}} & \multicolumn{2}{c}{\textbf{\texttt{MOM}$_k$}} & \\
\cmidrule(lr){2-3}\cmidrule(lr){4-5}
\boldmath$k$ & \textbf{CR} & \textbf{VOL} & \textbf{CR} & \textbf{VOL} & \textbf{$\Delta$ (pp)} \\
\midrule
 1 & 30.36 & 30.07 & 118.35 & 28.28 & $-$87.99 \\
 2 & 37.03 & 29.91 & 37.30 & 21.37 & $-$0.26 \\
 3 & 28.44 & 22.16 & 39.27 & 17.83 & $-$10.83 \\
 4 & 33.64 & 20.98 & 39.58 & 15.97 & $-$5.94 \\
\midrule
 5 & 74.19 & 20.82 & 37.25 & 15.54 & +36.94 \\
 6 & 98.82 & 18.62 & 32.85 & 14.80 & +65.97 \\
 7 & 79.61 & 18.91 & 26.10 & 14.63 & +53.51 \\
 8 & 65.19 & 18.54 & 22.87 & 14.34 & +42.32 \\
 9 & 60.08 & 19.76 & 20.78 & 14.04 & +39.30 \\
 10 & 45.46 & 18.99 & 23.88 & 13.79 & +21.58 \\
 11 & 45.46 & 18.99 & 20.61 & 13.85 & +24.85 \\
 12 & 42.74 & 18.33 & 18.95 & 13.23 & +23.80 \\
 13 & 41.10 & 18.10 & 21.06 & 13.30 & +20.04 \\
 14 & 44.80 & 18.11 & 19.86 & 13.18 & +24.95 \\
 15 & 47.69 & 18.23 & 16.03 & 13.37 & +31.65 \\
\bottomrule
\end{tabular}
\caption{\textbf{Momentum Filter Sensitivity.} Gross \texttt{CR} and VOL in percent. $\Delta$ is FIRMAS minus \texttt{MOM}$_k$ in pp.}
\label{tab:topk_sensitivity}
\end{table}

\onecolumn

\section{Allocation Rule Replays}
\label{app:rule_replays}

\begin{table}[H]
\centering
\footnotesize
\setlength{\tabcolsep}{4pt}
\begin{tabular}{@{}lrrrrrrrr@{}}
\toprule
\textbf{Eligibility rule} & \textbf{Elig.\ wk} & \textbf{Gross \texttt{CR}} & \textbf{Net \texttt{CR}} & \textbf{\texttt{VOL}} & \textbf{\texttt{SR}} & \textbf{\texttt{SOR}} & \textbf{\texttt{TUR}} & \textbf{Rebal.} \\
\midrule
\multicolumn{9}{@{}l}{\textit{Seed~42}} \\
FIRMAS (\texttt{FAVORABLE}, hold rule) & 29 & 74.19 & 58.03 & 20.82 & 2.65 & 3.88 & 55.49 & 20 \\
Non-\texttt{NEUTRAL} (\texttt{FAVORABLE} or \texttt{UNFAVORABLE}) & 44 & 97.54 & 64.93 & 20.29 & 3.33 & 5.67 & 108.13 & 41 \\
\texttt{UNFAVORABLE} only & 32 & 85.22 & 64.89 & 24.75 & 2.51 & 3.96 & 67.02 & 25 \\
\texttt{NEUTRAL} only & 52 & 15.77 & 3.62 & 17.02 & 0.81 & 1.06 & 45.00 & 48 \\
Momentum fallback ($Q_t=\emptyset$) & -- & 74.56 & 49.70 & 19.17 & 2.87 & 4.39 & 85.59 & 40 \\
\midrule
\multicolumn{9}{@{}l}{\textit{Mean over seeds 1--5}} \\
\texttt{FAVORABLE} & -- & 62.46 & 49.66 & 20.09 & 2.39 & 3.51 & -- & -- \\
Non-\texttt{NEUTRAL} & -- & 64.44 & 39.78 & 20.82 & 2.39 & 3.68 & -- & -- \\
\texttt{UNFAVORABLE} & -- & 58.51 & 41.41 & 23.28 & 1.99 & 3.12 & -- & -- \\
\texttt{NEUTRAL} & -- & 23.61 & 9.88 & 16.60 & 1.22 & 1.65 & -- & -- \\
\bottomrule
\end{tabular}
\caption{\textbf{Allocation Rule Replays.} Allocator replayed on the same briefs for seed~42 and across seeds 1--5 (means), with net \texttt{CR} deducting 26.97 bps per traded leg and the frozen data and market path held fixed across seeds.}
\label{tab:rule_replays}
\end{table}

\section{Collection Queries}
\label{app:query_examples}

\begin{table}[H]
\centering
\small
\setlength{\tabcolsep}{4pt}
\begin{tabularx}{\textwidth}{@{}>{\raggedright\arraybackslash}p{0.14\textwidth}>{\raggedright\arraybackslash}p{0.22\textwidth}>{\raggedright\arraybackslash}X@{}}
\toprule
\textbf{Family} & \textbf{Scope} & \textbf{Representative query} \\
\midrule
Industry & 9 facet queries per sub-industry. & \texttt{semiconductor equipment export controls compliance after:2024-12-31 before:2025-01-06} \\
Macroeconomics & All stocks, 9 facets with 5 queries per facet. & \texttt{economic growth outlook after:2024-12-31 before:2025-01-06} \\
Company & Per stock, 1 query for each of 14 facets. & \texttt{("ASML" OR "ASML.AS") financial results after:2024-12-31 before:2025-01-06} (facet \texttt{FinancialReport}). \texttt{("ASML" OR "ASML.AS") dividends after:2024-12-31 before:2025-01-06} (facet \texttt{Dividend}). \\
Controversy & Per stock, 9 predefined Boolean queries span 25 ESG topics in 4 categories. & \texttt{("ASML" OR "ASML.AS") AND ("antitrust" OR "anticompetitive" OR "monopoly" OR "class action" OR "patent infringement" OR "intellectual property dispute" OR "patent trolling" OR "lawsuit" OR "litigation") after:2024-12-31 before:2025-01-06} \\
Sustainability & Per stock, 2 keyword sets for each of 17 SDGs. & \texttt{("ASML" OR "ASML.AS") AND ("infrastructure" OR "buildings" OR "capital" OR "investment" OR "investing" OR "internet" OR "globalization" OR "globalisation" OR "industrialization" OR "value chain" OR "affordable credit" OR "industrial diversification") after:2024-12-31 before:2025-01-06} \\
\bottomrule
\end{tabularx}
\caption{\textbf{Collection Query Examples.} Frozen queries illustrated with ASML. The complete query set is available in the FIRMAS GitHub repository.}
\label{tab:query_examples}
\end{table}

\bigskip
\section{Agents, Objectives, and Tools}
\label{app:agent_tools}

\begin{table}[H]
\centering
\small
\renewcommand{\arraystretch}{0.95}
\setlength{\tabcolsep}{4pt}
\begin{tabularx}{\textwidth}{@{}>{\raggedright\arraybackslash}p{0.19\textwidth}>{\raggedright\arraybackslash}X>{\raggedright\arraybackslash}p{0.21\textwidth}@{}}
\toprule
\textbf{Agent} & \textbf{Objective} & \textbf{Tools} \\
\midrule
\multicolumn{3}{@{}l}{\textit{Investment Analysts (\textup{\texttt{L1A}})}} \\
Industry Analyst & Summarize documented sub-industry developments and separate facts from demand, cost, and competitive hypotheses. & \texttt{news\_search} \\
Macroeconomics Analyst & Summarize released macroeconomic data, revisions, and policy decisions. Keep the conditional outlook and transmission hypotheses separate. & \texttt{news\_search} \\
Company Analyst & Build a fundamental investment case from reported results and corporate events, with risks and catalysts that could move the stock price. & \texttt{news\_search} \\
Sustainability Analyst & Summarize disclosed sustainability measures and outcomes by SDG. Separate facts from materiality and impact hypotheses. & \texttt{news\_search}, \texttt{classify\_sdg} \\
Controversy Analyst & Summarize allegations, proceedings, responses, and remediation. Separate facts from materiality and remediation hypotheses. & \texttt{news\_search} \\
Quantitative Analyst & Summarize momentum, volatility, and trend measurements. Distinguish them from testable signal hypotheses. & \texttt{price\_momentum}, \texttt{volatility\_regime}, \texttt{trend} \\
Market Risk Analyst & Summarize measured volatility, drawdowns, tail-risk estimates, and liquidity proxies. Separate risk hypotheses from limitations. & \texttt{market\_risk}, \texttt{drawdown\_risk}, \texttt{historical\_tail\_risk}, \texttt{trading\_liquidity} \\
\midrule
\multicolumn{3}{@{}l}{\textit{Investment Directors (\textup{\texttt{L1B}})}} \\
Investment Director, Macro and Sector & Combine industry and macroeconomics notes into a factual overview. Provide a separate analysis of macroeconomic implications for the industry. & none \\
Investment Director, Equity and ESG & Company, sustainability, and controversy notes inform a factual overview and a separate analysis of implications for the investment case. & none \\
Investment Director, Quantitative Analytics & Combine quantitative and market risk notes into a factual overview, then analyze signals, downside risks, and liquidity risks separately. & none \\
\midrule
\multicolumn{3}{@{}l}{\textit{Investment Committee (\textup{\texttt{L2}})}} \\
Senior Equity Portfolio Manager & After weighing fundamentals, news, and market signals, coordinate deliberation and explain the final signal with the strongest counterevidence. & none \\
Quantitative Portfolio Manager & Evaluate momentum, volatility, trend, tail-risk, and liquidity measurements for emerging opportunities and risks. & none \\
Investment Risk Manager & Evaluate downside and liquidity risks, using factual counterevidence to challenge directional claims. & none \\
Responsible Investment Specialist & Assess sustainability developments and controversies for financial materiality, without automatic exclusions or ethical scores. & none \\
\bottomrule
\end{tabularx}
\caption{\textbf{Agents, Objectives, and Tools.} Agents across FIRMAS. Directors and committee members call no tools.}
\label{tab:agent_roles}
\end{table}

\section{Tool Details}

\begin{table}[H]
\centering
\small
\renewcommand{\arraystretch}{0.90}
\setlength{\tabcolsep}{4pt}
\begin{tabularx}{\textwidth}{@{}>{\raggedright\arraybackslash}p{0.22\textwidth}>{\raggedright\arraybackslash}X@{}}
\toprule
\textbf{Tool} & \textbf{Operations performed} \\
\midrule
\texttt{news\_search} & Return the top 5 excerpts by cosine similarity within the week and the analyst's scope. Remove duplicates and keep only new excerpts. \\
\texttt{classify\_sdg} & Assign one of 17 SDGs per excerpt with a confidence score. The sustainability analyst uses this tool. \\
\midrule
\texttt{price\_momentum} & Compute total returns over horizons from 1 week to 1 year using split- and dividend-adjusted closing prices. Compute 12--1 momentum. Its risk-adjusted form divides momentum by annualized volatility. Measure distance to 20/50/200-session moving averages and the 52-week high. \\
\texttt{volatility\_regime} & Calculate annualized volatility over 20/63/252 sessions. Include the exponentially weighted moving average (EWMA), range-based high--low estimators from Parkinson, Garman--Klass, and Yang--Zhang, and short/long ratios. \\
\texttt{trend} & Measure trend direction and strength using moving averages, log-linear slopes, and technical indicators. ADX over 14 sessions measures trend strength. Aroon over 25 sessions measures time since the most recent high or low. Donchian channels track the highest high and lowest low. The tool returns an up, down, or sideways label. \\
\midrule
\texttt{market\_risk} & Reports annualized volatility, downside deviation, worst day, share of negative days, skewness, and excess kurtosis over 252 sessions. \\
\texttt{drawdown\_risk} & Tracks maximum and current drawdown, peak and trough dates, and periods below the previous high over three years. \\
\texttt{historical\_tail\_risk} & Estimate historical value at risk (VaR), the worst daily loss at 95\% confidence, and expected shortfall from daily and 5-day returns. Expected shortfall measures the average loss beyond the VaR threshold. It requires $\ge5$ observations beyond the threshold. \\
\texttt{trading\_liquidity} & Measure volume, EUR traded value, Amihud illiquidity, zero-return and zero-volume day shares, and Corwin--Schultz and Roll spread estimates. Amihud illiquidity is price impact per unit of trading volume. Spread estimates infer the buy-sell price gap from daily prices. These measures describe liquidity rather than executable capacity, which is how much can be traded without moving the price. \\
\bottomrule
\end{tabularx}
\caption{\textbf{Analyst Tools.} Tools available to \texttt{L1A} investment analysts and their outputs.}
\label{tab:agent_tools}
\end{table}

\bigskip
\section{Stock Universe}
\label{app:universe}

\begin{table}[H]
\centering
\footnotesize
\renewcommand{\arraystretch}{0.9}
\setlength{\tabcolsep}{3pt}
\begin{tabularx}{\textwidth}{@{}llll>{\raggedright\arraybackslash}X@{}}
\toprule
\textbf{Company} & \textbf{Ticker symbol} & \textbf{Country} & \textbf{Sector} & \textbf{GICS Sub-Industry} \\
\midrule
ASML & \texttt{ASML.AS} & Netherlands & Information Technology & Semiconductor Materials \& Equipment \\
Novo Nordisk & \texttt{NOVO-B.CO} & Denmark & Health Care & Pharmaceuticals \\
Nestl\'{e} & \texttt{NESN.SW} & Switzerland & Consumer Staples & Packaged Foods \& Meats \\
AstraZeneca & \texttt{AZN.L} & United Kingdom & Health Care & Pharmaceuticals \\
Deutsche Telekom & \texttt{DTE.DE} & Germany & Communication Services & Integrated Telecommunication Services \\
Airbus & \texttt{AIR.PA} & France & Industrials & Aerospace \& Defense \\
Air Liquide & \texttt{AI.PA} & France & Materials & Industrial Gases \\
Herm\`{e}s & \texttt{RMS.PA} & France & Consumer Discretionary & Apparel, Accessories \& Luxury Goods \\
BP & \texttt{BP.L} & United Kingdom & Energy & Integrated Oil \& Gas \\
Iberdrola & \texttt{IBE.MC} & Spain & Utilities & Electric Utilities \\
British American Tobacco & \texttt{BATS.L} & United Kingdom & Consumer Staples & Tobacco \\
Munich Re & \texttt{MUV2.DE} & Germany & Financials & Reinsurance \\
AXA & \texttt{CS.PA} & France & Financials & Multi-line Insurance \\
UniCredit & \texttt{UCG.MI} & Italy & Financials & Diversified Banks \\
AB InBev & \texttt{ABI.BR} & Belgium & Consumer Staples & Brewers \\
\bottomrule
\end{tabularx}
\caption{\textbf{Evaluation Universe.} The 15 selected constituents of the STOXX Europe 50 as of December 31, 2024. GICS denotes the Global Industry Classification Standard.}
\label{tab:universe}
\end{table}

\section{Stock-Level Return Attribution}
\label{app:stock_attribution}

\begin{table}[H]
\centering
\footnotesize
\setlength{\tabcolsep}{3pt}
\begin{tabularx}{\textwidth}{@{}ll>{\raggedright\arraybackslash}Xrrrr@{}}
\toprule
\textbf{Stock} & \textbf{Country} & \textbf{Sector} & \textbf{Weeks held} & \textbf{Max span (wks)} & \textbf{Contrib. (pp)} & \textbf{Share (\%)} \\
\midrule
\texttt{UCG.MI} & Italy & Financials & 7 & 3 & $+25.09$ & $+33.8$ \\
\texttt{IBE.MC} & Spain & Utilities & 31 & 10 & $+21.12$ & $+28.5$ \\
\texttt{RMS.PA} & France & Consumer Discretionary & 3 & 3 & $+16.49$ & $+22.2$ \\
\texttt{DTE.DE} & Germany & Communication Services & 3 & 2 & $+7.78$ & $+10.5$ \\
\texttt{AIR.PA} & France & Industrials & 2 & 2 & $+5.60$ & $+7.6$ \\
\texttt{BATS.L} & United Kingdom & Consumer Staples & 4 & 2 & $+4.60$ & $+6.2$ \\
\texttt{MUV2.DE} & Germany & Financials & 1 & 1 & $+4.02$ & $+5.4$ \\
\texttt{ASML.AS} & Netherlands & Information Technology & 6 & 5 & $-10.51$ & $-14.2$ \\
\bottomrule
\end{tabularx}
\caption{\textbf{Stock-Level Return Attribution.} Contribution is value change net of trades over initial capital. Share is each stock's contribution divided by gross \texttt{CR} for the full backtest.}
\label{tab:stock_attribution}
\end{table}

\bigskip
\section{Leave-One-Stock-Out Analysis}
\label{app:loso}

\begin{table}[H]
\centering
\footnotesize
\setlength{\tabcolsep}{2pt}
\begin{tabular*}{\textwidth}{@{\extracolsep{\fill}}lrrrrrrrr@{}}
\toprule
\textbf{Excluded}
& \textbf{FIRMAS}
& \textbf{\texttt{MOM}}
& \textbf{$\Delta$ gross}
& \textbf{$\Delta$ net}
& \textbf{FIRMAS}
& \textbf{\texttt{MOM}}
& \textbf{FIRMAS}
& \textbf{\texttt{MOM}} \\
& \textbf{CR (\%)}
& \textbf{CR (\%)}
& \textbf{(pp)}
& \textbf{(pp)}
& \textbf{VOL (\%)}
& \textbf{VOL (\%)}
& \textbf{SR}
& \textbf{SR} \\
\midrule
\texttt{ABI.BR} & 74.19 & 37.25 & +36.94 & +23.85 & 20.82 & 15.54 & 2.65 & 1.96 \\
\texttt{AI.PA} & 74.19 & 37.25 & +36.94 & +23.85 & 20.82 & 15.54 & 2.65 & 1.96 \\
\texttt{AIR.PA} & 93.21 & 38.70 & +54.51 & +40.40 & 18.55 & 14.93 & 3.50 & 2.11 \\
\texttt{ASML.AS} & 95.66 & 39.17 & +56.49 & +42.44 & 19.20 & 15.16 & 3.46 & 2.10 \\
\texttt{AZN.L} & 74.19 & 37.25 & +36.94 & +23.85 & 20.82 & 15.54 & 2.65 & 1.96 \\
\texttt{BATS.L} & 90.74 & 32.61 & +58.13 & +43.79 & 19.26 & 16.11 & 3.31 & 1.69 \\
\texttt{BP.L} & 74.19 & 37.25 & +36.94 & +23.85 & 20.82 & 15.54 & 2.65 & 1.96 \\
\texttt{CS.PA} & 99.16 & 41.49 & +57.67 & +39.34 & 18.70 & 14.95 & 3.64 & 2.24 \\
\texttt{DTE.DE} & 70.49 & 36.53 & +33.96 & +22.32 & 20.13 & 15.90 & 2.63 & 1.89 \\
\texttt{IBE.MC} & 47.17 & 31.13 & +16.04 & +9.63 & 24.77 & 16.25 & 1.59 & 1.60 \\
\texttt{MUV2.DE} & 69.30 & 33.06 & +36.24 & +24.58 & 21.05 & 15.14 & 2.49 & 1.81 \\
\texttt{NESN.SW} & 74.19 & 37.25 & +36.94 & +23.85 & 20.82 & 15.54 & 2.65 & 1.96 \\
\texttt{NOVO-B.CO} & 74.19 & 37.25 & +36.94 & +23.85 & 20.82 & 15.54 & 2.65 & 1.96 \\
\texttt{RMS.PA} & 55.32 & 32.88 & +22.44 & +11.27 & 20.01 & 15.56 & 2.18 & 1.75 \\
\texttt{UCG.MI} & 98.68 & 23.40 & +75.28 & +60.09 & 18.55 & 14.36 & 3.65 & 1.37 \\
\bottomrule
\end{tabular*}
\caption{\textbf{Leave-One-Stock-Out Results.} Each row excludes one stock. $\Delta$ is FIRMAS minus \texttt{MOM} in pp, and net \texttt{CR} deducts 26.97 bps per traded leg. FIRMAS outperforms \texttt{MOM} on gross and net \texttt{CR} in every exclusion.}
\label{tab:loso_full}
\end{table}

\clearpage
\end{document}